%% file: main.tex
\documentclass{article}
\usepackage{iclr2027_conference,times}
\iclrfinalcopy

\input{math_commands.tex}

\usepackage{graphicx}
\usepackage{wrapfig}
\usepackage{booktabs}
\usepackage{makecell}
\usepackage{multirow}
\usepackage{algpseudocode}
\newcounter{pseudocode}
\usepackage{caption}
\usepackage{url}
\usepackage{hyperref}
\hypersetup{
  hidelinks,
  pdftitle={DSSF: Robust Latent State Construction for JEPA-Based Visual Planning},
  pdfauthor={Hongda Zhang, Yi Liu, Siao Liu, Ziqing Zhou, Chen Yuning, Linqiang Hu, Chun Ouyang, Zhongxue Gan}
}

\title{DSSF: Robust Latent State Construction for JEPA-Based Visual Planning}
\author{Hongda Zhang, Yi Liu, Siao Liu, Ziqing Zhou,\\[2pt]
        \textbf{Chen Yuning, Linqiang Hu, Chun Ouyang, Zhongxue Gan}}

\begin{document}
\maketitle
\pagestyle{plain}

\begin{figure}[tbhp]
  \centering
  \vspace{-0.3cm}
  \includegraphics[width=\textwidth]{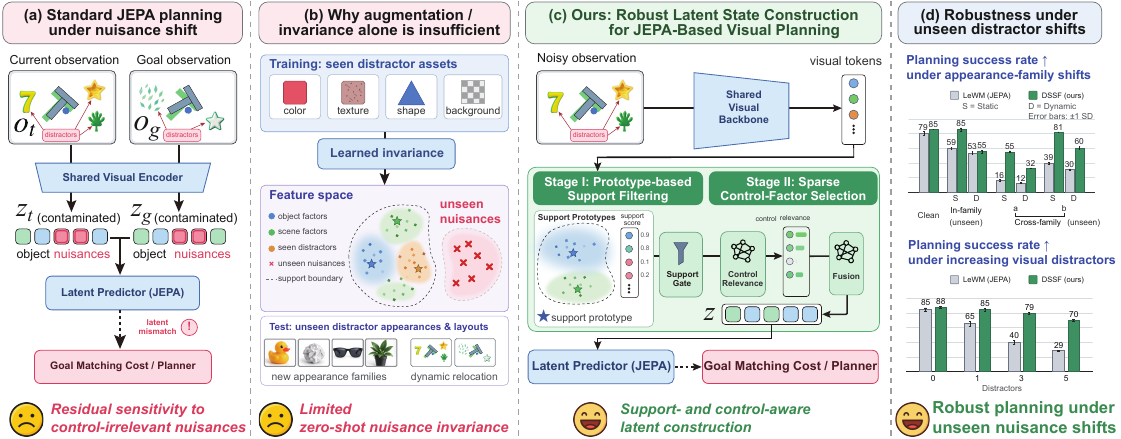}
  \caption{Method motivation.
        (a) In standard JEPA-based visual planning, nuisances in the current and goal observations may be encoded into the latent states, thereby interfering with latent prediction and goal matching.
        (b) Data augmentation typically adapts the model to perturbations observed during training, but may generalize poorly to unseen distractor appearances.
        (c) To address this limitation, we propose DSSF, which performs prototype-based support filtering followed by sparse control-factor selection before the JEPA latent predictor, constructing a more stable and control-relevant latent state from nuisance-corrupted observations.
        (d) The resulting representations enable more robust planning under increasing numbers of zero-shot visual distractors.}
  \label{fig:motivation}
\end{figure}

\begin{abstract}

Latent world models based on the Joint-Embedding Predictive Architecture provide an efficient approach to dynamics modeling for visual planning by predicting future representations rather than reconstructing pixels. However, latent prediction primarily optimizes the predictability of visual information and does not guarantee that the retained factors are relevant to control. Consequently, task-irrelevant backgrounds and visual distractors may be encoded into the latent state, perturbing state prediction and goal matching when previously unseen visual distractors occur at test time.
We propose DSSF, a two-stage latent-state construction method for improving planning robustness under unseen visual distractors. In the first stage, learnable prototypes model the feature-space support of non-distractor visual factors and filter out local factors that are not supported by the training distribution. In the second stage, DSSF sparsely selects information relevant to action-conditioned dynamics from the retained factors to construct a compact latent state. In this way, DSSF separately models whether a visual factor is supported by the training distribution and whether it is relevant to control, thereby suppressing both unseen distractors and in-distribution yet control-irrelevant information.
We evaluate unseen distractor instances and cross-family distractors to systematically assess planning robustness under increasingly severe shifts in distractor appearance and count.
Across multiple continuous-control tasks, DSSF better preserves clean-setting planning performance and consistently outperforms strong baselines under unseen distractors and cross-family distractor-appearance shifts, indicating that its robustness does not rely on memorizing the appearances of training distractors.

\end{abstract}

\section{Introduction}
\label{sec:introduction}
Predicting action consequences from high-dimensional visual observations is fundamental to embodied planning and control. World models allow agents to evaluate candidate action sequences through learned dynamics without repeated interaction with the environment \citep{hafner2019planet,schrittwieser2020muzero,hafner2025dreamerv3}. More recently, large-scale world foundation models such as NVIDIA Cosmos have extended this paradigm toward reusable physical simulation for robotics and autonomous systems \citep{nvidia2025cosmos}. However, pixel-space prediction must model decision-irrelevant details such as textures, lighting, and backgrounds. Learning dynamics in a compact latent space reduces this burden and focuses model capacity on useful state information.

The Joint-Embedding Predictive Architecture (JEPA) provides a reconstruction-free approach to world modeling by predicting future representations rather than pixels \citep{assran2023ijepa}. Recent methods extend this idea to action-conditioned latent dynamics and planning through latent rollouts and goal matching \citep{zhou2025dinowm,sobal2025pldm}. LeWorldModel further shows that a visual encoder and dynamics predictor can be trained end-to-end from raw pixels using latent prediction and representation regularization \citep{maes2026leworldmodel}. Yet avoiding pixel reconstruction does not ensure that latent representations discard task-irrelevant information. Predictive objectives reward predictability, but predictability does not imply control relevance. Stable backgrounds, textures, and visual distractors may therefore enter the latent state even when they are unrelated to control. When such factors change at test time, they can perturb current and goal representations, affecting latent dynamics and planning \citep{toso2026invariantjepa}. Learning stable and control-relevant representations under unseen visual nuisance shifts thus remains a key challenge for latent world models.

Data augmentation can improve robustness to visual variations seen during training \citep{yarats2021image,drg}, but it does not explicitly determine whether a new visual factor should enter the dynamics representation. Conversely, useful invariance must preserve task-relevant dynamical information \citep{hrssm,toso2026invariantjepa}. We therefore study nuisance shifts where visual appearance changes while the underlying task state, action space, and environment dynamics remain unchanged. Under this setting, we decompose latent state construction into two questions: whether a visual factor is supported by the non-distractor training distribution, and whether a supported factor is relevant to action-conditioned dynamics.

Based on this decomposition, we propose DSSF (Distribution-Supported Sparse Control Factors). In the first stage, learnable Support prototypes model the multimodal structure of non-distractor visual factors, and a Support Gate filters local factors with insufficient training-distribution support. Here, support approximates the feature-space support of the training data rather than a calibrated density or general OOD criterion. In the second stage, DSSF applies sparse Control-Factor Selection to the retained factors and aggregates the selected ones into a latent state for dynamics prediction and planning. DSSF thus separately handles unsupported unseen factors and supported but control-irrelevant information.
DSSF is an encoder-side state construction module compatible with the LeWM predictor and latent planning pipeline. It is trained end-to-end with a single augmented visual input stream using latent prediction, representation regularization, support supervision, and auxiliary action recovery. To test whether DSSF learns a transferable factor-selection mechanism rather than memorizing training distractor appearances, we evaluate generalization from held-out in-family instances to unseen distractor-appearance families.
Our main contributions are:
\begin{itemize}
    \item We show that visual predictability in latent predictive world models does not necessarily imply control relevance. We therefore decompose latent state construction under unseen visual distractors into two problems: determining whether a visual factor is supported by the training distribution and identifying control-relevant factors among the supported ones.
    \item We propose DSSF, a two-stage latent state construction method that first filters local factors lacking training-distribution support with learnable Support prototypes, and then applies sparse Control-Factor Selection to construct a compact action-conditioned latent state.
    \item We evaluate DSSF across multiple continuous-control tasks and zero-shot generalization across unseen distractor appearances from unseen in-family instances to cross-family distractors. DSSF preserves clean-setting planning performance while reducing degradation under increasing visual interference and improving latent prediction and planning robustness under unseen distractors.
\end{itemize}

\section{Related Work}
\label{sec:related_work}

\paragraph{JEPA-based World Models for Planning.}
World models support planning by learning action-conditioned dynamics and rolling out imagined futures~\cite{wang2026univla, im2026twinvla}. Compared with generative world models that reconstruct future observations, Joint-Embedding Predictive Architectures (JEPAs) learn dynamics in compact latent spaces by predicting future representations. DINO-WM learns action-conditioned dynamics over frozen DINOv2 features, PLDM jointly learns representations and predictors with VICReg-style regularization, temporal constraints, and inverse dynamics, and LeWorldModel (LeWM) further simplifies stable end-to-end training using next-embedding prediction and SIGReg
\citep{zhou2025dinowm,sobal2025pldm,maes2026leworldmodel}.
Recent work further improves JEPA world models through representation regularization and action-sensitive latent dynamics
\citep{zhao2026subjepa,zhang2026deltajepa}.
These advances show that reconstruction-free latent dynamics can support effective visual planning, but they primarily address representation collapse and action sensitivity rather than how unseen visual nuisances affect latent states and downstream planning.

\paragraph{Robust Visual Representations under Nuisance Shifts.}
Robustness to background changes and task-irrelevant distractors has been widely studied in visual control~\citep{drg,hrssm}.
Visual generalization in RL has been studied through stable augmentation~\citep{hansen2021svea}, spectral masking~\citep{huang2022srm}, pretrained visual encoders~\citep{yuan2022pieg}, and latent disentanglement with associative memory~\citep{batra2025alda}. Complementary approaches promote task-relevant representations through bisimulation~\citep{zhang2021dbc}, task-informed abstractions~\citep{fu2021tia}, empowerment~\citep{bharadhwaj2022infopower}, and posterior-predictability regularization~\citep{zhu2023repo}.
JEPA-Bisim~\citep{toso2026invariantjepa} uses bisimulation-based invariance to suppress task-irrelevant visual variations in JEPA-based planning. SMWM~\citep{ivashkov2026sensorimotor} uses inverse dynamics to learn action-relevant latent representations.
Building on this line of work, DSSF separates training-distribution support from control relevance through prototype-based Support Filtering and sparse Control-Factor Selection for offline, reward-free JEPA planning.

\section{Method}
\label{sec:method}

We propose DSSF, a two-stage latent-state construction method for JEPA-based planning under unseen visual distractors. As shown in Fig.~\ref{fig:method_overview}, DSSF first filters local visual factors unsupported by the training distribution and then sparsely selects control-relevant factors to construct the latent state used by action-conditioned dynamics. The two stages separate distributional support from control relevance: a frequently observed static background may be well supported yet irrelevant to dynamics, whereas an unseen distractor may lack training-distribution support.

\subsection{Problem Setup and Framework Overview}
\label{sec:method_overview}

\begin{figure}[tb]
  \centering
  \includegraphics[width=\textwidth]{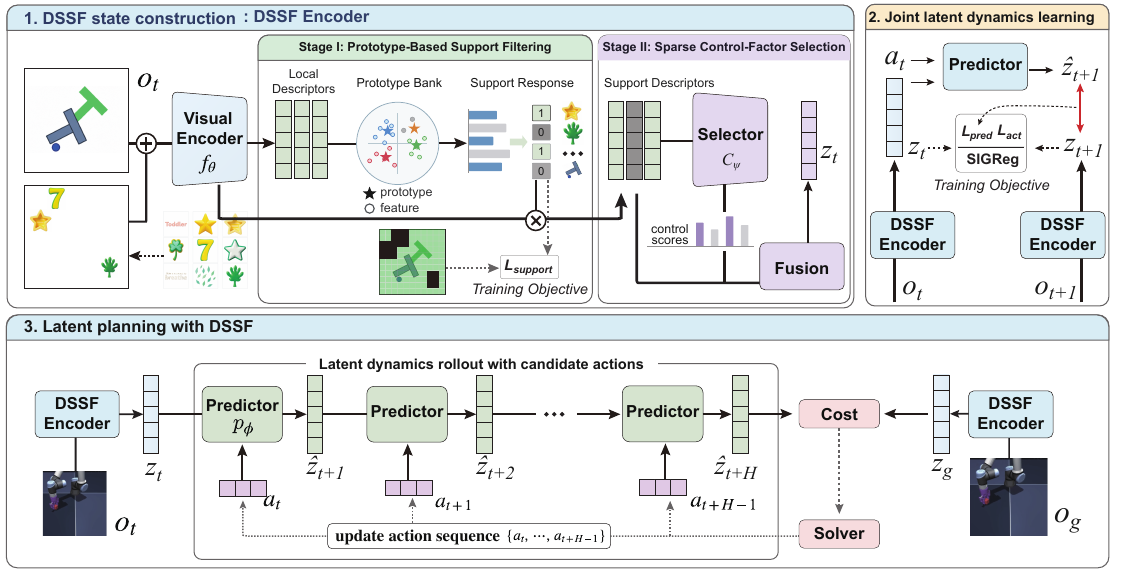}
  \caption{
  \textbf{Overview of DSSF.}
  DSSF constructs a compact latent state through two-stage selection: Prototype-Based Support Filtering identifies spatial locations supported by the training visual distribution, while Sparse Control-Factor Selection selects and fuses a small set of Control factors into $z_t$.
  During training, the encoder and predictor are jointly trained with support, prediction, SIGReg, and auxiliary action objectives.
  During planning, CEM optimizes candidate action sequences through latent rollout and terminal goal matching.
  }
  \label{fig:method_overview}
\end{figure}

We consider fully offline, reward-free learning of a visual world model. The training data consist of trajectories of visual observations and actions, where $o_t$ denotes the visual observation at time $t$, and $a_t$ denotes the action that transitions the environment from $o_t$ to $o_{t+1}$.
We focus on observation-level nuisance shifts, under which the appearance of the visual observation changes while the underlying task state, action space, and environment dynamics remain unchanged.
We denote an observation affected by a visual distractor as $\tilde{o}_t=A(o_t;d)$, where $A$ denotes the visual distractor augmentation operator and $d$ denotes the nuisance factor.
A standard latent world model encodes the visual observation into a latent state $z_t$ and predicts the next state from the current state and action:
\begin{equation}
  z_t=E(\tilde{o}_t), \qquad \hat{z}_{t+1}=P(z_t,a_t).
\end{equation}

Although this reconstruction-free formulation avoids pixel-level prediction of future observations, latent prediction alone does not specify which visual information should enter the state representation.
Predictable backgrounds, textures, and even task-irrelevant distractors may therefore be retained and, when they change at test time, perturb both latent dynamics and goal matching.

\begingroup
DSSF redesigns the construction of the latent state from visual observations. As shown in Fig.~\ref{fig:method_overview}, a shared visual backbone (ResNet-18) extracts shallow features $\mathbf{H}_t^s$ and deep features $\mathbf{H}_t^d$ after its 5th and 9th main-path convolutional layers, corresponding to its first and second residual stages. For a $224\times224$ input, these feature maps have dimensions $64\times56\times56$ and $128\times28\times28$, respectively.

We align them as
\postdisplaypenalty=10000
\begin{equation}
    \mathbf{P}_t=\mathcal{U}_2(\mathbf{H}_t^s),
    \qquad
    \mathbf{F}_t=\Pi_{1\times1}(\mathbf{H}_t^d),
    \label{eq:aligned_feature_maps}
\end{equation}
where $\mathcal{U}_2$ denotes PixelUnshuffle(2) and $\Pi_{1\times1}$ is a learnable $1\times1$ convolution with 192 output channels. On the common $28\times28$ grid, $i=28u+v$ indexes spatial coordinate $(u,v)$, where $u,v\in\{0,\ldots,27\}$. The corresponding channel vectors in $\mathbf{P}_t$ and $\mathbf{F}_t$ are $p_{t,i}\in\mathbb{R}^{256}$ ($d_s=256$) and $f_{t,i}\in\mathbb{R}^{192}$, respectively. Stage I uses the local appearance information in $p_{t,i}$ to estimate whether each location is supported by the training visual distribution and generate a spatial Support Gate that filters $f_{t,i}$. The retained deep features form Support descriptors, from which Stage II selects Control factors to construct the latent state.
\endgroup

\subsection{DSSF State Construction}
\label{sec:dssf}

\subsubsection{Stage I: Prototype-Based Support Filtering.}
The objective of this stage is to determine whether the local visual content at each location is supported by the training visual distribution.
Let $p_{t,i}\in\mathbb{R}^{d_s}$ denote the shallow feature extracted by the backbone at location $i$.
To represent the diverse modes of visual factors in the training data, we maintain a Support prototype bank $\mathcal{S}=\{s_k\}_{k=1}^{K_s}$ comprising $K_s$ learnable vectors, where $s_k\in\mathbb{R}^{d_s}$.
For each shallow feature $p_{t,i}$, we compute its cosine similarity with every Support prototype and take the maximum similarity as the Support response at that location:
\begin{equation}
R_{t,i}
=
\max_{k=1,\ldots,K_s}\operatorname{cos}(p_{t,i},s_k).
\label{eq:support_response}
\end{equation}

Our use of learnable prototypes and local feature matching is conceptually related to prototype-based visual representation learning~\citep{caron2020swav} and feature-bank anomaly detection~\citep{roth2022patchcore}, respectively. A local feature produces a high Support response as long as it matches at least one prototype, whereas its response decreases when it matches none of the prototypes.
We normalize the Support response to $\bar R_{t,i}\in[0,1]$ and threshold it at $\tau$ to obtain a binary spatial mask, which we term the Support Gate:
$G_{t,i}=\mathbf{1}[\bar R_{t,i}\geq\tau]$.
Here, $R_{t,i}$ denotes a prototype-based support score relative to the non-distractor visual patterns observed during training.
Its role is to determine whether the local content can be supported by the non-distractor visual patterns learned from the training data.

\paragraph{Learning the Support Prototypes.}
To learn this support structure, we randomly add synthetic distractors to the original visual observations during training, with the augmentation procedure simultaneously providing the corresponding spatial masks. The distractor mask is used only to indicate which regions should be learned as non-distractor visual patterns and which regions are affected by a distractor.
Because convolutional features have nonzero receptive fields, features near a distractor boundary may be influenced by both normal and distractor regions. We therefore partition the spatial locations into three subsets: regions sufficiently far from the distractor form the positive set $\mathcal{P}$, regions directly affected by the distractor form the negative set $\mathcal{N}$, and ambiguous locations near the boundary form $\mathcal{I}$ and are excluded from support supervision.
Positive labels for $\mathcal I$ may encourage nuisance retention, whereas negative labels may suppress useful scene information. These locations are excluded only from $\mathcal L_{\mathrm{sup}}$; their forward selection remains governed by the learned Support Gate and Control-Factor Selector.
The support loss encourages high Support responses in positive regions while suppressing the responses in negative regions:
\begin{equation}
\mathcal{L}_{\mathrm{sup}}
=
\frac{1}{2}
\operatorname{BCE}(\bar R_{\mathcal{P}},1)
+
\frac{1}{2}
\operatorname{BCE}(\bar R_{\mathcal{N}},0).
\label{eq:support_loss}
\end{equation}

The prototype bank therefore learns the feature-space support of non-distractor visual factors in the training data, rather than the categories of distractors encountered during training. At test time, neither a distractor mask nor prior knowledge of the distractor category or appearance is required.

The Support Gate does not directly constitute the final state; instead, it filters the deep features aligned with the shallow feature space. For the deep feature $f_{t,i}$ at location $i$, we add a two-dimensional positional encoding $q_i$ and use $G_{t,i}$ to determine whether the feature proceeds to the next stage. We term the retained deep features Support descriptors.
However, being supported by the training distribution does not necessarily make a feature relevant to control. Stable backgrounds and static textures, for example, may also receive high Support responses. DSSF therefore performs a second stage of sparse selection.

\subsubsection{Stage II: Sparse Control-Factor Selection}
\label{sec:control_factor_selection}

Stage II addresses the second question: which information among the Support descriptors should enter the latent state used for action-conditioned dynamics?
A shared Control-Factor Selector assigns a Control score $c_{t,i}$ to each Support descriptor. Without explicit semantic supervision, the score is learned end-to-end through the latent-dynamics learning and auxiliary action-recovery objectives, reflecting each visual factor's priority for state construction.
To prevent all information that passes the Support Gate from entering the latent state, we retain only the $K_c$ Support descriptors with the highest Control scores. These top-$K_c$ selected features are defined as Control factors.

Let $H_t$ denote the index set of the selected Control factors. After normalizing their Control scores into weights $\alpha_{t,i}$, we construct the final latent state as $z_t=\operatorname{Projector}\!\left(W_o\sum_{i\in H_t}\alpha_{t,i}f_{t,i}\right)$, where $W_o\in\mathbb{R}^{192\times192}$ is a learnable output projection matrix applied before the projector.
The Control scores therefore determine both which Support descriptors are selected as Control factors and how much each selected factor contributes to the final state.
Taken together, the two stages play distinct but complementary roles. Stage I preferentially removes information that lacks support under the training visual distribution, keeping the input to the Control-Factor Selector within the supported region as much as possible. Stage II further removes supported but redundant factors that contribute little to action-conditioned dynamics. Through this two-stage selection, DSSF compresses high-dimensional visual observations into a more compact latent state.

\subsection{Latent Dynamics Learning}
\label{sec:latent_dynamics}

The latent state constructed by DSSF is used directly for action-conditioned dynamics learning. Given adjacent training observations $\tilde{o}_t$ and $\tilde{o}_{t+1}$, the shared DSSF encoder produces $z_t$ and $z_{t+1}$, respectively. The action-conditioned predictor estimates the next state from the current latent state and action as $\hat{z}_{t+1}=P_{\phi}(z_t,a_t)$.
The latent prediction loss constrains the predicted state to match the latent state encoded from the actual next observation:
$
  \mathcal{L}_{\mathrm{pred}}=\|\hat{z}_{t+1}-z_{t+1}\|_2^2
$.
Following LeWM \citep{maes2026leworldmodel}, we also apply SIGReg to the final latent representation to maintain representational diversity and prevent representation collapse.
However, future latent prediction alone may still bias the state representation toward easily predictable static information. We therefore introduce an auxiliary action-recovery objective used only during training. Given adjacent latent states $z_t$ and $z_{t+1}$, an action decoder $D_{\omega}$ recovers the ground-truth action $a_t$ responsible for the state transition. The corresponding action-recovery loss is
\begin{equation}
\mathcal{L}_{\mathrm{act}}
=
\left\|
D_{\omega}\!\left([z_t;z_{t+1}]\right)
-
a_t
\right\|_2^2.
\label{eq:action_loss}
\end{equation}

This objective does not imply that action recoverability is strictly equivalent to control relevance. Instead, we use it as an additional training signal that encourages the final latent state to retain information capable of distinguishing transitions between adjacent states. The action decoder is used only during training and does not participate in latent rollout or planning at test time.

The complete model is jointly optimized using
\begin{equation}
\mathcal{L}
=
\mathcal{L}_{\mathrm{pred}}
+
\lambda_{\mathrm{sig}}
\mathcal{L}_{\mathrm{SIGReg}}
+
\lambda_{\mathrm{sup}}
\mathcal{L}_{\mathrm{sup}}
+
\lambda_{\mathrm{act}}
\mathcal{L}_{\mathrm{act}}.
\label{eq:total_loss}
\end{equation}

Here, $\mathcal{L}_{\mathrm{pred}}$ learns the action-conditioned latent dynamics, $\mathcal{L}_{\mathrm{SIGReg}}$ maintains representational diversity, $\mathcal{L}_{\mathrm{sup}}$ learns the support structure of the training visual distribution, and $\mathcal{L}_{\mathrm{act}}$ provides an auxiliary signal for state construction that is related to dynamic changes.
Appendix~\ref{app:training_details} provides the training pseudocode (Algorithm~\ref{alg:dssf_training}), gradient estimator for discrete selection, and training configuration.

\subsection{Latent Planning with DSSF}
\label{sec:latent_planning}

Once trained, DSSF changes only how the latent state is constructed from real visual observations before being passed to the latent dynamics; it leaves the subsequent latent-planning pipeline unchanged.
Given a current visual observation $o_t$ and a goal image $o_g$, the same DSSF encoder maps them to the current state $z_t=E_{\mathrm{DSSF}}(o_t)$ and goal state $z_g=E_{\mathrm{DSSF}}(o_g)$, respectively.
For a candidate action sequence $A_{t:t+H-1}=\{a_t,\ldots,a_{t+H-1}\}$, the predictor performs an autoregressive rollout from $z_t$ in latent space:
$\hat{z}_{t+k+1}
=
P_{\phi}
\left(
\hat{z}_{t+k},
a_{t+k}
\right),
\hat{z}_t=z_t.$
Each candidate action sequence is evaluated by the distance between its predicted terminal state and the latent goal state:
$J(A_{t:t+H-1})
=
\left\|
\hat{z}_{t+H}
-
z_g
\right\|_2^2.$
We then optimize the candidate action sequences using the Cross-Entropy Method and adopt receding-horizon model predictive control: after executing the action selected by the current optimization step, the agent obtains a new visual observation and repeats the planning procedure above.

\section{Experiments}
\label{sec:experiments}

Our experiments address four questions.
First, can DSSF improve the robustness of latent planning to visual distractors across tasks?
Second, does this robustness generalize beyond training distractors to unseen in-family instances and cross-family nuisance shifts?
Third, do Prototype-Based Support Filtering and Sparse Control-Factor Selection contribute as intended?
Finally, do these gains incur substantial training or planning costs?

\subsection{Experimental Setup}

\begin{figure}[bhtp]
  \centering
  \includegraphics[width=0.8\textwidth]{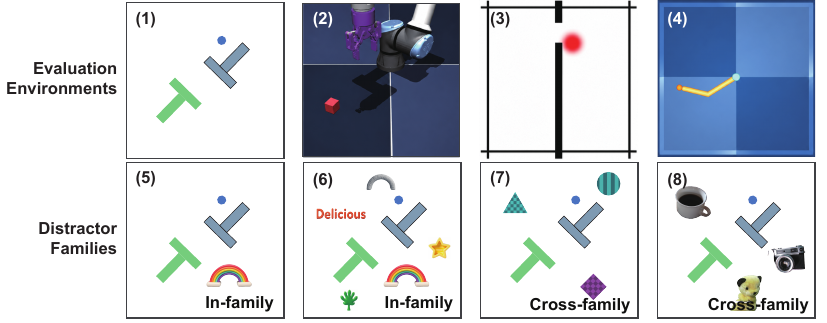}
  \caption{Evaluation environments and distractor families. Top: Push-T, OGBench-Cube, Two-Room, and Reacher. Bottom: in-family distractors with one and five instances, followed by cross-family geometric shapes and real-object images.}
  \label{fig:evaluation_environments}
\end{figure}

\textbf{Environments.}
We evaluate DSSF in four continuous-control environments: Two-Room, Reacher, Push-T, and OGBench-Cube, covering 2D navigation, planar robotic-arm control, contact-rich 2D manipulation, and 3D robotic manipulation, respectively.
Each environment is evaluated with $0$ (clean), $1$, $3$, or $5$ randomly overlaid visual distractors; Figure~\ref{fig:evaluation_environments} shows representative inputs.
During training, DSSF augments clean observations with transparent toy-style assets sampled from a PrismLayersPro distractor bank. At evaluation, we use disjoint held-out assets from the same appearance family and two unseen distractor-appearance families, Shapes and Real-object. These three families share the same overlay mechanism; Appendix~\ref{app:visual_distractors} details their sources, construction procedures, and Static/Dynamic evaluation protocols. Section~\ref{sec:3d_distractors} additionally evaluates 3D distractors rendered directly in OGBench-Cube.

\textbf{Baselines and Training Protocol.}
We compare DSSF with LeWM, PLDM, DINO-WM, and DINO-WM+Prop~\citep{maes2026leworldmodel,sobal2025pldm,zhou2025dinowm}.
We additionally evaluate Sensorimotor World Models (SMWM)~\citep{ivashkov2026sensorimotor}, which uses inverse dynamics to learn action-relevant representations.
DINO-WM uses a frozen DINOv2 visual encoder, while DINO-WM+Prop additionally receives proprioceptive inputs. Following the task coverage in LeWM~\citep{maes2026leworldmodel}, we report DINO-WM+Prop results only for Two-Room and Push-T and mark the remaining tasks as unavailable.
DSSF uses ResNet-18 as its visual backbone; Appendix~\ref{app:encoder_ablation} compares alternative backbones and motivates this choice. For controlled module-level ablations, CNN-LeWM denotes LeWM with its visual encoder replaced by the same ResNet-18 backbone, to which we add DSSF and/or the auxiliary action decoder.
All methods use the same goal-conditioned planning protocol and CEM budget. DSSF uses the epoch-10 checkpoint on all four tasks. Unless otherwise specified, each condition is evaluated over 500 episodes for each of three evaluation seeds with a fixed trained checkpoint, and we report the mean $\pm$ standard deviation across seeds. Our primary metric is the planning success rate, denoted by $SR@n$ for $n\in\{0,1,3,5\}$ distractors.
Appendix~\ref{app:computational_efficiency} reports parameter counts, FLOPs, and end-to-end CEM latency, while Appendix~\ref{app:selection_hyperparameters} details the choices of the number of Support prototypes and the Control Top-$K$ ratio.

\subsection{Robust Planning under Increasing Visual Distractors}

\begin{figure}[t!]
  \centering
  \includegraphics[width=\textwidth]{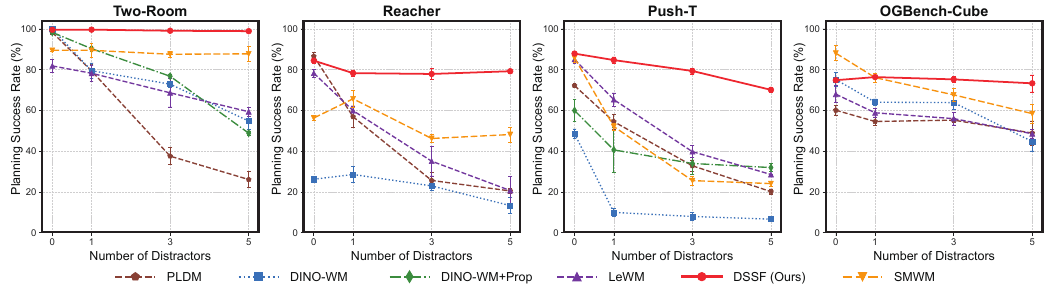}
  \caption{Robust planning under increasing visual distractors. We report the planning success rates of different methods in the four environments with $0$, $1$, $3$, and $5$ visual distractors. DSSF maintains more stable planning performance as the visual interference increases. Complete numerical results are provided in Appendix~\ref{app:detailed_planning_results}.}
  \label{fig:Planning_under_Increasing_Visual_Distractors}
\end{figure}

We first evaluate the planning robustness of different world models as visual interference increases. Specifically, we add $0$, $1$, $3$, or $5$ visual distractors to Two-Room, Reacher, Push-T, and OGBench-Cube and report the corresponding planning success rates in Fig.~\ref{fig:Planning_under_Increasing_Visual_Distractors}. Except in the clean setting, all distractors in this experiment are procedurally generated random geometric shapes that never appear during training. This experiment therefore also evaluates planning robustness under increasingly severe cross-family nuisance shifts.
DSSF remains competitive with the best clean-setting baselines on Two-Room, Reacher, and Push-T. On OGBench-Cube, SMWM achieves higher clean success than DSSF ($88.13\%$ versus $74.87\%$), but DSSF outperforms it with five distractors ($73.33\%$ versus $58.47\%$). DSSF achieves the highest success rate with five distractors on all four tasks and shows the smallest decline from clean performance. From the clean setting to five distractors, its success rate decreases by only $0.67$, $5.20$, $17.80$, and $1.54$ percentage points, respectively. These results show that DSSF more reliably preserves latent-planning performance under increasing visual interference.

\subsection{Zero-Shot Generalization to Unseen Distractors}
\label{sec:zero_shot_nuisance}

\begin{table}[t]
    \centering
    \caption{
    Zero-shot generalization across distractor appearances on Push-T.
    \textbf{In-family} uses unseen distractor instances from the same appearance family as training,
    while \textbf{Shapes} and \textbf{Real-object} introduce unseen cross-family distractors.
    In \textbf{Static}, distractor locations are shared between the initial and goal observations;
    in \textbf{Dynamic}, their locations differ.
    All non-clean conditions use five distractors per observation.
    No fine-tuning or test-time adaptation is used.
    }
    \label{tab:zero_shot_nuisance}

    \resizebox{\textwidth}{!}{
    \begin{tabular}{lccccccc}
        \toprule
        & \multirow{2}{*}{Clean}
        & \multicolumn{2}{c}{In-family}
        & \multicolumn{2}{c}{Cross-family: Shapes}
        & \multicolumn{2}{c}{Cross-family: Real-object} \\
        \cmidrule(lr){3-4}
        \cmidrule(lr){5-6}
        \cmidrule(lr){7-8}

        Method
        &
        & Static $\uparrow$
        & Dynamic $\uparrow$
        & Static $\uparrow$
        & Dynamic $\uparrow$
        & Static $\uparrow$
        & Dynamic $\uparrow$ \\
        \midrule

        PLDM
        & $72.20 \pm 0.92$
        & $53.93 \pm 2.34$
        & $50.87 \pm 0.99$
        & $20.20 \pm 1.31$
        & $13.13 \pm 1.36$
        & $45.13 \pm 0.83$
        & $40.27 \pm 0.64$ \\

        DINO-WM
        & $48.67 \pm 2.31$
        & $39.07 \pm 2.14$
        & $34.93 \pm 0.70$
        & $6.67 \pm 1.15$
        & $6.67 \pm 2.31$
        & $33.87 \pm 0.31$
        & $27.13 \pm 1.10$ \\

        DINO-WM+Prop
        & $60.00 \pm 5.29$
        & $53.87 \pm 1.27$
        & $47.73 \pm 2.64$
        & $32.00 \pm 2.00$
        & $21.13 \pm 1.55$
        & $51.00 \pm 2.78$
        & $41.80 \pm 1.93$ \\

        LeWM
        & $85.07 \pm 2.04$
        & $59.93 \pm 1.17$
        & $53.53 \pm 2.30$
        & $28.60 \pm 0.20$
        & $12.60 \pm 0.35$
        & $39.40 \pm 1.25$
        & $30.60 \pm 1.11$ \\

        \textbf{DSSF (Ours)}
        & $\mathbf{87.93 \pm 0.99}$
        & $\mathbf{85.53 \pm 2.14}$
        & $\mathbf{55.20 \pm 2.00}$
        & $\mathbf{70.13 \pm 1.21}$
        & $\mathbf{32.93 \pm 0.23}$
        & $\mathbf{81.67 \pm 0.50}$
        & $\mathbf{60.53 \pm 2.01}$ \\
        \bottomrule
    \end{tabular}
    }
\end{table}

To test whether DSSF learns transferable robustness rather than memorizing training distractors, we evaluate it on Push-T using unseen in-family instances and two cross-family distractor-appearance distributions: geometric shapes and real-object images. No fine-tuning or test-time adaptation is used. For each family, Static keeps distractor locations fixed between the initial and goal observations, whereas Dynamic changes them, making latent-space goal matching more challenging. For consistency, the Clean and Shapes-Static columns reuse the corresponding Push-T evaluation runs reported in Table~\ref{tab:detailed_planning_results}.
As shown in Table~\ref{tab:zero_shot_nuisance}, DSSF achieves the highest success rate in all six nuisance settings. Under cross-family Shapes, it outperforms the strongest baseline by 38.13 and 11.80 percentage points in the Static and Dynamic settings, respectively; under Real-object distractors, the corresponding gains are 30.67 and 18.73 points. These results indicate that DSSF generalizes beyond the appearance family of its training distractors, including when distractor correspondence between the current and goal observations is disrupted.

\subsubsection{Generalization to 3D Distractors}
\label{sec:3d_distractors}

To test transfer beyond image overlays, we evaluate OGBench-Cube with three randomly sampled 3D objects rendered directly in the scene. The object bank combines real-world scans from HouseCat6D~\citep{jung2024housecat6d} with geometric models (Appendix~\ref{app:distractor_families}). Each setting is evaluated over 500 episodes per seed across three evaluation seeds. As shown in Table~\ref{tab:3d_distractors}, DSSF outperforms LeWM by 16.53 percentage points under 3D distractors, with a smaller drop from clean performance (5.07 versus 14.73 points). These results support transfer across distractor-generation mechanisms and a downstream planning benefit in more realistic simulated scenes. Appendix~\ref{app:3d_planning_failures} presents a paired clean/cluttered planning case.

\begin{table}[tb]
    \centering
    \caption{Planning success rates (\%) on OGBench-Cube with three scene-rendered 3D distractors. Values are mean $\pm$ standard deviation across three evaluation seeds. $\Delta$ denotes the drop from clean performance in percentage points.}
    \label{tab:3d_distractors}
    \begin{tabular}{lccc}
        \toprule
        Method & Clean $\uparrow$ & 3D distractors $\uparrow$ & $\Delta$ $\downarrow$ \\
        \midrule
        LeWM & $68.00 \pm 4.16$ & $53.27 \pm 2.08$ & 14.73 \\
        DSSF & $\mathbf{74.87} \pm 0.31$ & $\mathbf{69.80} \pm 1.60$ & \textbf{5.07} \\
        \bottomrule
    \end{tabular}
\end{table}

\subsection{Qualitative Analysis of DSSF}
\label{sec:qualitative_analysis}

\begin{figure}[tbhp]
    \centering
    \includegraphics[width=0.85\textwidth]{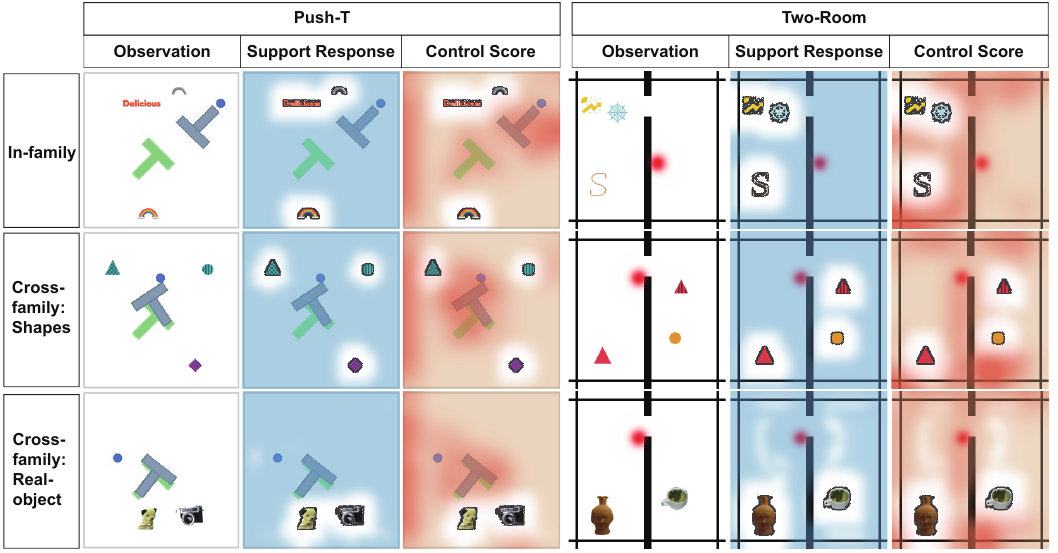}
    \caption{
Qualitative visualization of DSSF on Push-T and Two-Room.
Columns show the observation, prototype-based Support response, and Control score; rows show in-family, cross-family Shapes, and cross-family Real-object distractors.
}
    \label{fig:mechanism_visualization}
\end{figure}

As shown in Fig.~\ref{fig:mechanism_visualization}, Support Filtering suppresses distractor regions while preserving the principal task structure across nuisance families, including Shapes and Real-object appearances unseen during training. The Control score further concentrates on task-relevant regions, primarily the agent and T-shaped block in Push-T and the agent and navigation structure in Two-Room. Together, these examples support the intended division of labor: Support Filtering rejects unsupported nuisance factors, while Control-Factor Selection retains information relevant to latent dynamics. Appendix~\ref{app:stage1_support_generalization} quantifies this behavior by treating $1-\bar R_{t,i}$ as a local distractor score. Across the four tasks, Stage I achieves macro-average AUROC values of $99.97\%$, $97.74\%$, and $99.77\%$ on held-out in-family, Shapes, and Real-object distractors, respectively. These results indicate that its filtering is not limited to memorizing the distractor instances used for optimization.

\subsection{Ablation Studies}
\label{sec:ablation}

To analyze the contribution of each component to robustness against visual distractors, we conduct two sets of ablation studies. Except for the component being removed, all variants use the same training data, distractor augmentation, visual backbone, latent predictor, and planning protocol to ensure a fair comparison.

\paragraph{Module-level ablation.}

\begin{table}[htbp]
    \centering
    \caption{
    Module-level ablation on Push-T under increasing numbers of visual distractors.
    All variants use the same distractor augmentation and planning protocol.
    $\Delta_{0\rightarrow5}$ denotes the decrease in success rate from the clean setting to five distractors; lower is better.
    }
    \label{tab:module_ablation}
    \resizebox{0.85\textwidth}{!}{
        \begin{tabular}{lccccc}
            \toprule
            Method
            & SR@0 $\uparrow$
            & SR@1 $\uparrow$
            & SR@3 $\uparrow$
            & SR@5 $\uparrow$
            & $\Delta_{0\rightarrow5}$ $\downarrow$ \\
            \midrule

            CNN-LeWM
            & \textbf{88.93 $\pm$ 0.61}
            & 63.87 $\pm$ 2.84
            & 35.27 $\pm$ 2.55
            & 23.33 $\pm$ 3.45
            & 65.60 \\

            DSSF only
            & 61.20 $\pm$ 1.25
            & 55.33 $\pm$ 0.42
            & 52.20 $\pm$ 0.35
            & 32.27 $\pm$ 0.76
            & 28.93 \\

            Action decode only
            & 88.67 $\pm$ 0.83
            & 63.80 $\pm$ 1.97
            & 57.60 $\pm$ 0.72
            & 37.20 $\pm$ 2.60
            & 51.47 \\

            \textbf{Full model}
            & 87.93 $\pm$ 0.99
            & \textbf{84.73 $\pm$ 1.63}
            & \textbf{79.40 $\pm$ 1.40}
            & \textbf{70.13 $\pm$ 1.21}
            & \textbf{17.80} \\

            \bottomrule
        \end{tabular}
    }
\end{table}

Using CNN-LeWM---LeWM with its visual encoder replaced by ResNet-18---as the common base, we evaluate the $2\times2$ combinations of DSSF and auxiliary action decoding: neither component, each component alone, and both components (Full model). As shown in Table~\ref{tab:module_ablation}, DSSF alone reduces $\Delta_{0\rightarrow5}$ from $65.60$ to $28.93$ percentage points, but lowers the clean success rate to $61.20\%$, suggesting that factor selection without action-recovery supervision may discard dynamics-relevant information. Action decoding alone preserves clean performance ($88.67\%$) but still incurs a $51.47$-point drop under five distractors.
Combining both components retains a clean success rate of $87.93\%$ and achieves $70.13\%$ with five distractors, yielding the smallest performance drop of $17.80$ points. These results indicate that the two components are complementary: DSSF filters factors lacking training-distribution support, while action decoding encourages the retained representation to capture state-transition information. Appendix~\ref{app:action_decoding} provides qualitative evidence for this effect, showing that action decoding shifts Control-factor selection from static backgrounds toward the pusher and T-shaped block.

\paragraph{Internal ablation of DSSF.}

\begin{table}[tb]
    \centering
    \caption{
        Internal ablation study of DSSF on Push-T under structured distractors and Gaussian noise.
        All results report planning success rate (\%).
        Structured distractors use 500 episodes per seed; Gaussian noise uses 50.
        For Gaussian noise, Low, Medium, and High correspond to
        $\sigma=0.03$, $0.08$, and $0.15$, respectively,
        with pixel values normalized to $[0,1]$.
    }
    \label{tab:dssf_internal_ablation}

    \resizebox{\textwidth}{!}{
      \begin{tabular}{@{}lccccccc@{}}
        \toprule

        \multirow{2}{*}{\textbf{Method}}
        & \multicolumn{4}{c}{\textbf{Number of Distractors}}
        & \multicolumn{3}{c}{\textbf{Gaussian Noise}} \\

        \cmidrule(lr){2-5}
        \cmidrule(lr){6-8}

        & SR@0 $\uparrow$
        & SR@1 $\uparrow$
        & SR@3 $\uparrow$
        & SR@5 $\uparrow$
        & Low
        & Medium
        & High \\

        \midrule

        Support Only
        & 86.20 $\pm$ 0.35
        & 81.27 $\pm$ 1.63
        & 75.47 $\pm$ 0.61
        & \textbf{70.13 $\pm$ 0.61}
        & 36.00 $\pm$ 5.29
        & 18.00 $\pm$ 2.00
        & 10.00 $\pm$ 5.29 \\

        Control Only
        & 78.47 $\pm$ 1.14
        & 76.20 $\pm$ 0.80
        & 69.60 $\pm$ 0.40
        & 63.60 $\pm$ 1.04
        & \textbf{80.67 $\pm$ 1.15}
        & \textbf{66.00 $\pm$ 9.17}
        & \textbf{35.33 $\pm$ 3.06} \\

        \textbf{Full DSSF}
        & \textbf{87.93 $\pm$ 0.99}
        & \textbf{84.73 $\pm$ 1.63}
        & \textbf{79.40 $\pm$ 1.40}
        & \textbf{70.13 $\pm$ 1.21}
        & 80.00 $\pm$ 3.46
        & 64.67 $\pm$ 6.11
        & 32.67 $\pm$ 7.57 \\

        \bottomrule
    \end{tabular}
    }
\end{table}

We compare three variants: Support Only, which retains Prototype-Based Support Filtering and densely aggregates the features passing the Support Gate; Control Only, which fixes the Support Gate to one and applies only Sparse Control-Factor Selection; and Full DSSF, which combines both stages. We evaluate them under local structured distractors of increasing number and global Gaussian noise.
For Gaussian noise, we apply $\tilde{o}=\operatorname{clip}(o+\epsilon,0,1)$, $\epsilon\sim\mathcal N(0,\sigma^2I)$, to all pixels and RGB channels of both current and goal images, with RGB values in $[0,1]$ and $\sigma$ specified in Table~\ref{tab:dssf_internal_ablation}. Here, $\operatorname{clip}(\cdot,0,1)$ clamps each RGB value to $[0,1]$. Each new observation receives independently sampled noise, while the noisy goal is fixed within each episode. Model parameters and environment dynamics remain unchanged.
As shown in Table~\ref{tab:dssf_internal_ablation}, Support Only consistently outperforms Control Only under structured distractors, while Full DSSF improves over Support Only with zero to three distractors and matches it with five. This suggests that Support Filtering plays the primary role in suppressing localized nuisance factors, with Control Selection providing additional removal of control-irrelevant information. Under Gaussian noise, however, Support Only degrades sharply, whereas the two variants containing Control Selection remain substantially more robust. Although Control Only has slightly higher mean success rates than Full DSSF, the differences are small relative to the reported variability. Overall, Support Filtering is most effective for localized structured nuisances, while Control Selection is important for robustness to global perturbations.

\section{Conclusion}

The central insight of this work is that the robustness of visual world models depends not only on the predictive quality of latent dynamics, but also on which visual information is allowed to enter the latent state. Our experiments show that prototype-based support filtering is particularly effective at suppressing local structured distractors, whereas sparse control-factor selection is more robust to global visual noise. Beyond image overlays, the additional OGBench-Cube experiment shows that DSSF retains its planning advantage with scene-rendered 3D distractors. Robustness to changes in illumination, background, viewpoint, or camera configuration, and transfer to real robots, remain to be established. Future work will investigate these settings alongside adaptive support estimation and factor-selection strategies.

\subsection*{AI use statement}

We used OpenAI's ChatGPT/Codex to assist with translation and software implementation. We additionally used these tools to edit portions of the manuscript for clarity and concision, locate and summarize relevant literature, format LaTeX and references, and check the numerical and cross-reference consistency of the manuscript. The research method and experimental protocol were determined by the authors. Generative AI was not used to generate, select, or process experimental data, and all reported measurements were obtained from experiments conducted by the authors. All AI-assisted text and code were manually reviewed, revised, and verified by the authors. Citations were checked against the original sources, and AI-assisted code was validated through author-run experiments and tests. The authors take full responsibility for the final manuscript, code, claims, and results.

\subsection*{Reproducibility statement}

The supplementary material submitted to ICLR includes the constructed nuisance datasets and our implementations of the evaluated baselines. Section~\ref{sec:experiments} specifies the evaluation protocol, metrics, and random-seed setting. Appendix~\ref{app:visual_distractors} documents the distractor sources, generation procedures, and test-set construction; Appendix~\ref{app:stage1_support_generalization} reports the quantitative Stage-I analysis; Appendix~\ref{app:selection_hyperparameters} explains the selection of the main DSSF hyperparameters; and Appendices~\ref{app:detailed_planning_results} and~\ref{app:training_details} provide numerical results and training configurations. These details are intended to support independent reimplementation and verification. The core DSSF implementation is undergoing internal team review and will be released in stages as the corresponding components complete that review.

\bibliographystyle{iclr2027_conference}
\bibliography{refs}

\newpage
\appendix

\section{Visual Distractor Sets and Evaluation Protocol}
\label{app:visual_distractors}

This section describes the three overlay-based visual distractor families used for zero-shot evaluation and the common evaluation protocol. These overlays modify only the RGB inputs of the current observation and goal image, without changing the underlying physical state or environment dynamics. We also describe the 3D object bank used in Section~\ref{sec:3d_distractors}.

\subsection{Distractor Families}
\label{app:distractor_families}

\begin{figure}[htbp]
    \centering
    \begin{minipage}[t]{0.46\textwidth}
        \centering
        \includegraphics[width=\linewidth]{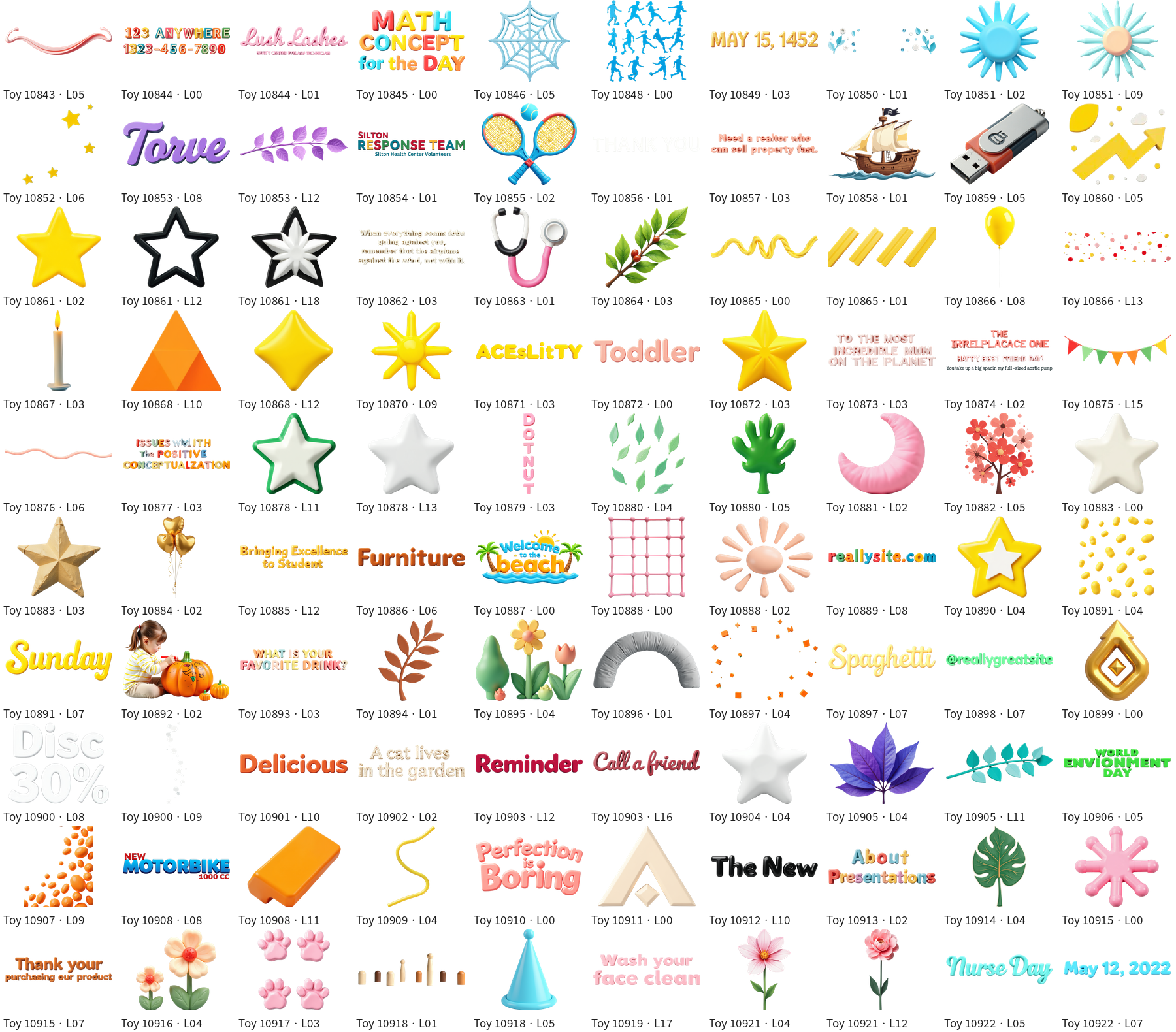}
        \small (a) In-family
    \end{minipage}
    \hfill
    \begin{minipage}[t]{0.46\textwidth}
        \centering
        \includegraphics[width=\linewidth]{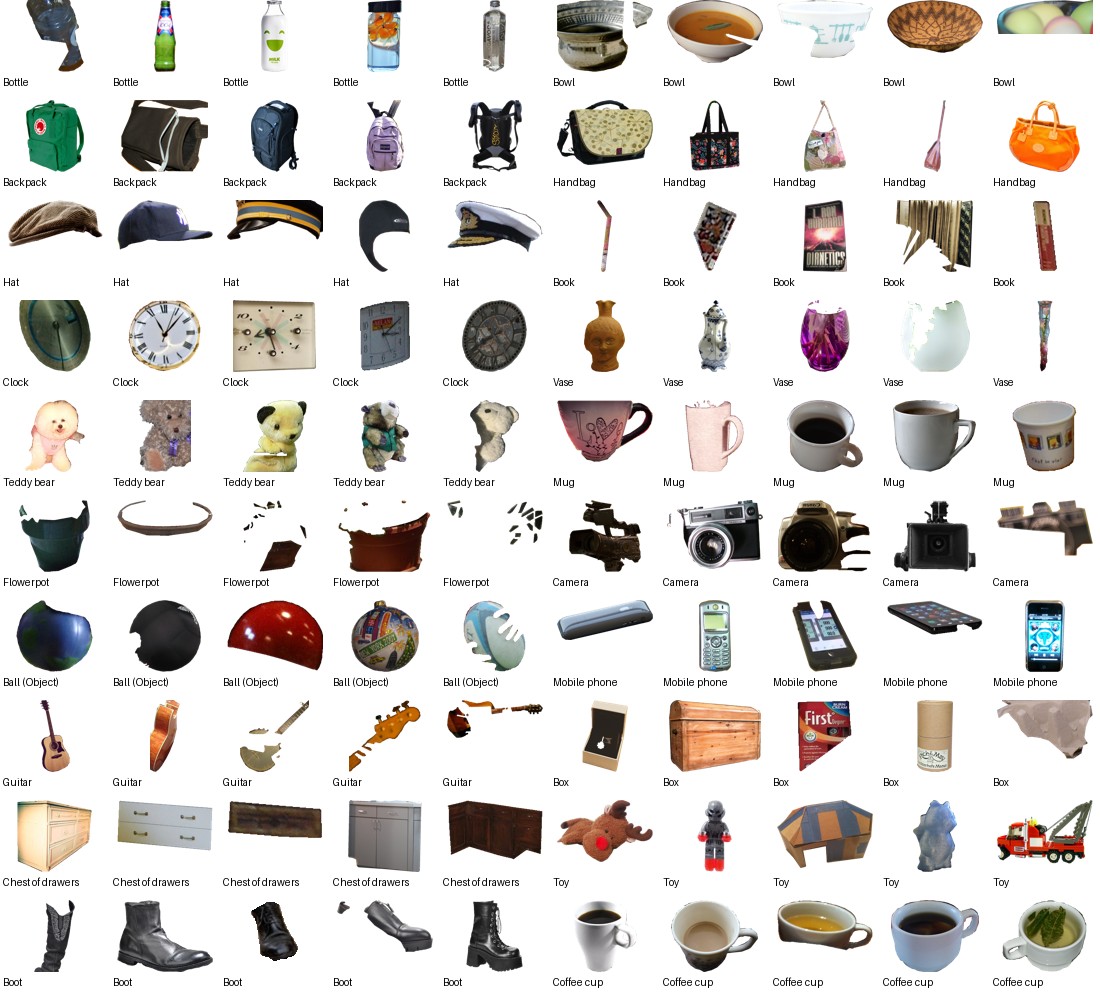}
        \small (b) Real-object
    \end{minipage}

    \par\vspace{2mm}
    \begin{minipage}{\textwidth}
        \centering
        \includegraphics[width=\linewidth]{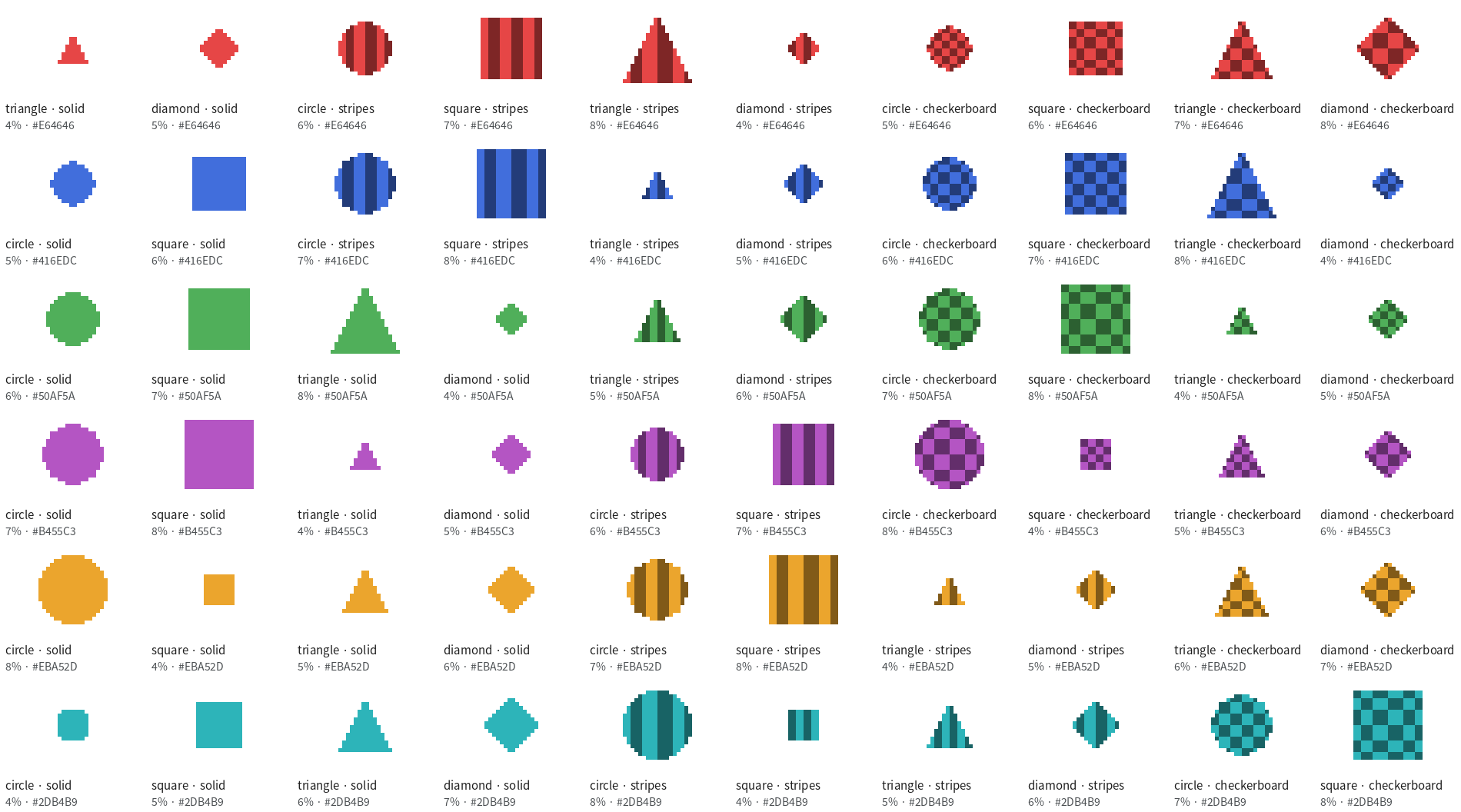}\par
        {\small (c) Shapes\par}
    \end{minipage}

    \caption{
    Examples of the three distractor families: (a) held-out toy-style assets from PrismLayersPro (In-family), (b) object cutouts from Open Images (Real-object), and (c) procedurally generated geometric patterns (Shapes). Assets are enlarged for visibility; their displayed sizes do not reflect evaluation-time sizes.
    }
    \label{fig:distractor_sets}
\end{figure}

Figure~\ref{fig:distractor_sets} shows representative appearances from the three distractor families. In-family distractors evaluate instance-level generalization within the training appearance family, whereas Shapes and Real-object distractors evaluate cross-family generalization.

\textbf{In-family.}
The training distractor bank consists of transparent \textit{toy-style} image assets from PrismLayersPro~\citep{chen2025prismlayers}. Evaluation uses held-out assets from the same appearance family that are never used for parameter updates; each evaluation instance samples one object from each of five distinct source-asset groups.

\textbf{Cross-family: Shapes.}
This set combines four shapes (circle, square, triangle, and diamond), three textures (solid, stripes, and checkerboard), and six colors, yielding $4\times3\times6=72$ discrete appearances. The generation and scaling procedure is given in Algorithm~\ref{alg:shape_generation} and is independent of the image-asset bank used during training.

\textbf{Cross-family: Real-object.}
We use object cutouts from the Open Images validation split~\citep{kuznetsova2020open}, comprising five instances from each of 20 categories. Each evaluation instance samples one object from each of five distinct categories. These images are excluded from training and are used to assess cross-family generalization to realistic object appearances.

All three distractor families are introduced by resizing and compositing localized visual elements at sampled image positions. The protocol therefore evaluates generalization across distractor appearances, counts, and current--goal layouts while holding the nuisance-generation mechanism fixed.

\begin{center}
    \setlength{\fboxsep}{8pt}
    \fbox{%
    \begin{minipage}{\dimexpr\textwidth-2\fboxsep-2\fboxrule\relax}
    \small
    \setlength{\baselineskip}{12pt}
    \setlength{\parskip}{0pt}
    \renewcommand{\algorithmicrequire}{\textbf{Input:}}
    \refstepcounter{pseudocode}\label{alg:shape_generation}
    \textbf{Algorithm~\thepseudocode: Procedural shape generation}
    \begin{algorithmic}[1]
        \Require Number of distractors $N=5$; image size $H\times W$.
        \For{$j=1,\ldots,N$}
            \State Sample a shape $g\in\{\text{circle, square, triangle, diamond}\}$.
            \State Sample a texture $r\in\{\text{solid, stripes, checkerboard}\}$.
            \State Sample a color $c$ from the six-color palette.
            \State Sample target area ratio $u\sim\mathcal{U}(0.002,0.006)$.
            \State Render an RGBA sprite $D_j$ using $(g,r,c)$.
            \State Resize $D_j$ to target nontransparent area $uHW$, preserving its aspect ratio.
            \State Limit its longest side to $0.28\min(H,W)$.
        \EndFor
        \State \Return $\{D_j\}_{j=1}^{N}$.
    \end{algorithmic}
    \medskip
    \textit{In-family and Real-object distractors use image assets with the same size-sampling rule.}
    \end{minipage}%
    }
\end{center}

\begin{figure}[tbp]
    \centering
    \includegraphics[width=0.8\textwidth]{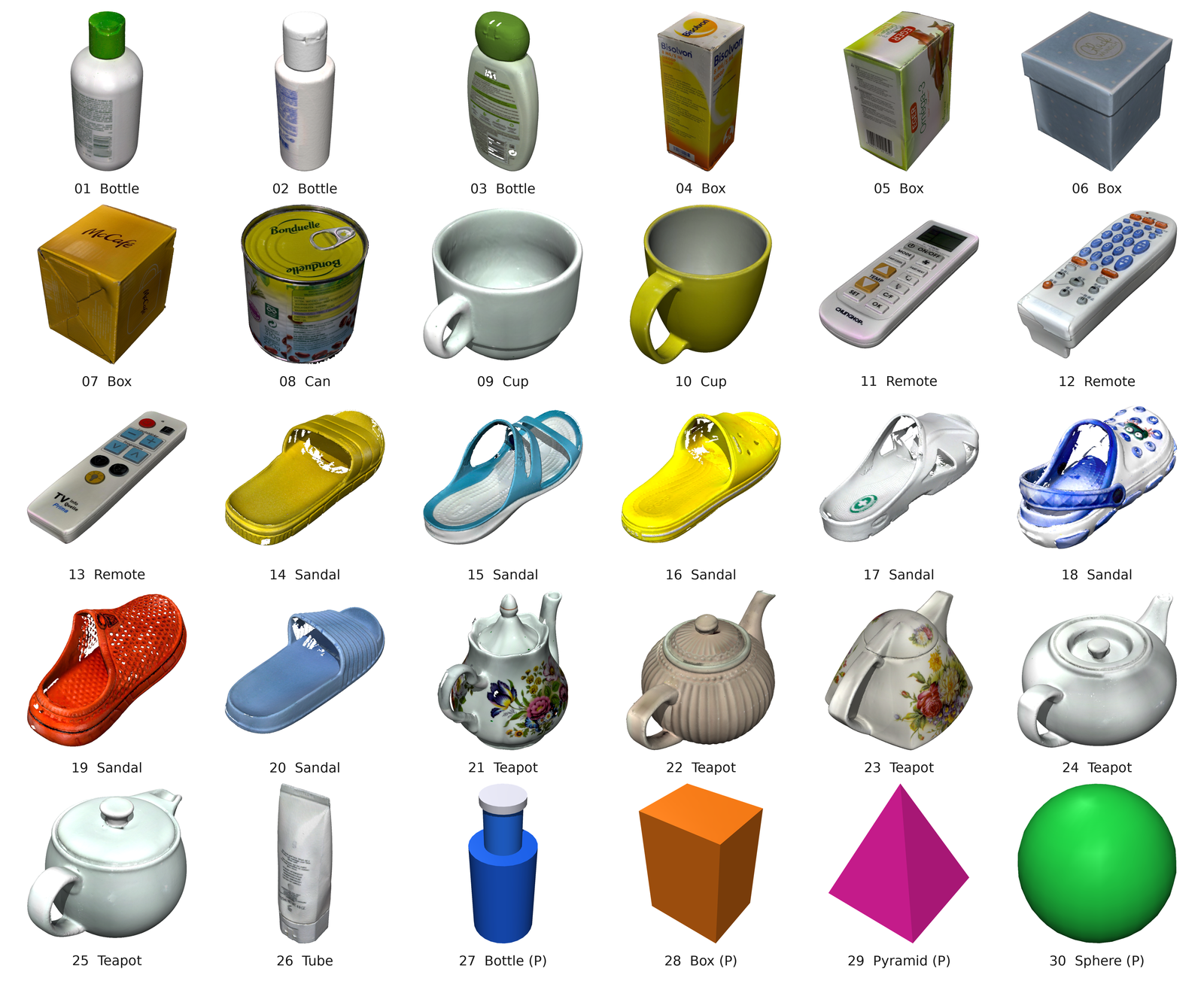}
    \caption{The 30-object bank for 3D distractor evaluation on OGBench-Cube. Objects 1--26 are household-object scans from HouseCat6D; objects 27--30, marked (P), are geometric models. All 30 objects are eligible for sampling. These previews show individual assets rather than evaluation scenes.}
    \label{fig:3d_distractor_bank}
\end{figure}

\paragraph{Scene-rendered 3D distractors.}
For the additional OGBench-Cube experiment, we construct a bank of 30 objects: 26 household-object scans from HouseCat6D~\citep{jung2024housecat6d} and four geometric models. Figure~\ref{fig:3d_distractor_bank} previews this bank, including bottles, cups, remotes, shoes, and teapots. Each evaluation scene contains three objects randomly sampled from the full bank and rendered as 3D scene objects.

\subsection{Evaluation Settings}
\label{app:distractor_injection}

The following count, size, and layout settings apply to the three overlay-based distractor families.

\paragraph{Background-constrained placement.}
We place overlays on the background to isolate task-irrelevant visual interference from information loss caused by directly occluding task objects. Background masks are obtained from the following task-specific rules, using 8-bit RGB values.

\textit{Push-T and Two-Room.} A pixel is background only when $R=G=B=255$.

\textit{Reacher.} Background pixels satisfy $G-R\geq15$, $B-G\geq15$, and $|R+B-2G|\leq4$. These relations cover the blue checkerboard and illumination gradients, including RGB values $(34,69,103)$ and $(73,109,147)$; the golden links and cyan joints do not satisfy them.

\textit{OGBench-Cube.} The blue-gray checkerboard floor, e.g., RGB $(29,41,58)$ and $(54,64,89)$, can resemble arm components and shadows in color, so we use a spatial reference under the fixed camera. The reference is the per-pixel median of 128 calibration frames from the training data. Trusted reference locations satisfy $G-R\geq5$, $B-G\geq10$, $B\leq180$, and $|B-1.4G|\leq3$, match at least half the calibration frames within the RGB tolerance, and belong to a background component connected to the image boundary. At runtime, a pixel is background only if it lies in this trusted region and its maximum absolute RGB-channel deviation from the reference is at most 3; all other pixels are protected.

The complement of each background mask is dilated by three pixels to form the protected region. Training placements are randomly sampled outside the union of protected regions across the clip, rejecting visible footprints that overlap protected regions or previously placed distractors. One accepted layout is shared across all clip frames. Evaluation layouts use the background intersection of a reference subtrajectory, and foreground protection is reapplied to each new observation to preserve moving task objects. These RGB masks guide augmentation and the resulting synthetic Support supervision; neither the masks nor the background reference are inputs to the visual encoder.

\begin{figure}[tbp]
    \centering
    \includegraphics[width=0.65\textwidth]{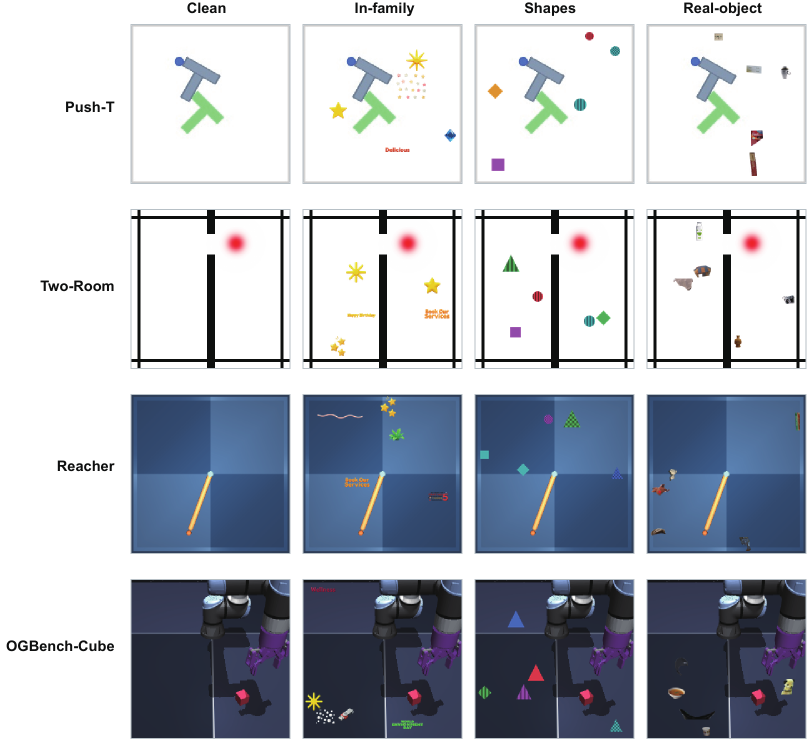}
    \caption{
    Static distractor examples on four tasks. Each row shows the same clean observation followed by three independently sampled layouts, each containing five distractors from one family. These examples illustrate the visual inputs, not additional planning results or the goal-position changes used in Dynamic evaluation.
    }
    \label{fig:four_task_distractor_examples}
\end{figure}

\paragraph{Count and size.}
We use a common count and size configuration for all three distractor families. Each image contains between zero and five injected objects, and the target nontransparent area of each object is sampled uniformly from $0.2\%$--$0.6\%$ of the image area. For a $224\times224$ input, this range corresponds to approximately 100--301 pixels. Each object is resized while preserving its aspect ratio, and the longest side of its bounding box is capped at $28\%$ of the shorter image dimension (approximately 63 pixels). Consequently, the actual area may be constrained by this side-length limit, and objects do not share a fixed width or height. Figure~\ref{fig:four_task_distractor_examples} illustrates Static injection on Push-T, Two-Room, Reacher, and OGBench-Cube. Within each row, the three distractor families are added to the same clean observation to facilitate comparison of their appearance and scale in the task image. The figure illustrates input construction only and does not report additional planning results.

\paragraph{Static versus Dynamic.}
In the \textbf{Static} setting, distractors occupy the same locations in the current observation and goal image. In the \textbf{Dynamic} setting, object identities, appearances, and sizes remain fixed, but their positions in the goal image are resampled. Subsequent online observations retain the layout of the initial observation. Dynamic evaluation therefore measures spatial misalignment between the current and goal observations rather than distractors that move continuously over time.
All methods are evaluated zero-shot, without fine-tuning or test-time adaptation. For a given task and random seed, all methods share the same physical evaluation instances and use identical distractor layouts under each nuisance condition to ensure a fair comparison.

\section{Quantitative Analysis of Stage-I Support Filtering}
\label{app:stage1_support_generalization}

We quantitatively evaluate whether the Stage-I Support Response separates distractor-affected local regions from valid clean regions beyond the distractor assets used for gradient-based optimization. This analysis treats Stage I as a local binary separator; it does not interpret the Support Response as a calibrated probability, density estimate, or general OOD score.

\paragraph{Protocol.}
For each of Push-T, Two-Room, Reacher, and OGBench-Cube, we evaluate one trained DSSF checkpoint on 500 deterministically sampled cases from the validation trajectory split, with one frame selected per case. Each image contains five distractors. We consider three test families: toy-style assets held out from gradient-based optimization, cross-family geometric Shapes, and cross-family Real-object cutouts. For a given case, the three families share the same clean frame, object centers, and target alpha areas; the target area of each object is sampled from $0.2\%$--$0.6\%$ of the image area. This controls for placement and nominal size when comparing appearance families.

We evaluate the $28\times28$ Stage-I grid. A cell containing visible distractor pixels is labeled positive, and the nuisance score is defined as $1-\bar R_{t,i}$, where $\bar R_{t,i}$ is the normalized Support Response. A higher nuisance score therefore indicates lower support. Cells directly covered by a distractor are retained as positives. Valid clean cells serve as negatives, while clean cells within three grid cells of a distractor are excluded to avoid ambiguous receptive-field contamination, following the Support-loss construction used during training.

\paragraph{Metrics.}
We report AUROC, AUPRC, and FPR@95TPR. The latter is the fraction of valid clean cells incorrectly rejected at a per-case threshold that attains at least $95\%$ nuisance recall. Metrics are computed separately for each case and then averaged. The $95\%$ confidence intervals are obtained from 2,000 bootstrap resamples of the 500 cases, rather than by treating spatial cells within an image as independent samples. The four-task macro average assigns equal weight to each task.

\begin{table}[tbp]
    \centering
    \small
    \caption{Stage-I separation of distractor-affected and valid clean grid cells across appearance families. Values are percentages and report the case-macro mean with the $95\%$ case-bootstrap confidence interval in brackets. Higher AUROC and AUPRC are better; lower FPR@95TPR is better.}
    \label{tab:stage1_support_generalization}
    \setlength{\tabcolsep}{4pt}
    \resizebox{\textwidth}{!}{%
    \begin{tabular}{llccc}
        \toprule
        Task & Distractor family & AUROC $\uparrow$ & AUPRC $\uparrow$ & FPR@95TPR $\downarrow$ \\
        \midrule
        Push-T & In-family held-out & 99.87 [99.80, 99.93] & 99.86 [99.78, 99.92] & 1.40 [0.58, 2.39] \\
        & Cross-family: Shapes & 90.99 [90.08, 91.88] & 89.48 [88.41, 90.52] & 53.86 [49.43, 58.10] \\
        & Cross-family: Real-object & 99.96 [99.94, 99.98] & 99.91 [99.86, 99.94] & 0.01 [0.00, 0.02] \\
        \addlinespace
        Two-Room & In-family held-out & 100.00 [100.00, 100.00] & 100.00 [100.00, 100.00] & 0.00 [0.00, 0.00] \\
        & Cross-family: Shapes & 100.00 [100.00, 100.00] & 100.00 [100.00, 100.00] & 0.00 [0.00, 0.00] \\
        & Cross-family: Real-object & 100.00 [100.00, 100.00] & 100.00 [100.00, 100.00] & 0.00 [0.00, 0.00] \\
        \addlinespace
        Reacher & In-family held-out & 100.00 [100.00, 100.00] & 100.00 [100.00, 100.00] & 0.00 [0.00, 0.00] \\
        & Cross-family: Shapes & 100.00 [100.00, 100.00] & 100.00 [100.00, 100.00] & 0.00 [0.00, 0.00] \\
        & Cross-family: Real-object & 100.00 [100.00, 100.00] & 100.00 [100.00, 100.00] & 0.00 [0.00, 0.00] \\
        \addlinespace
        OGBench-Cube & In-family held-out & 100.00 [100.00, 100.00] & 100.00 [100.00, 100.00] & 0.00 [0.00, 0.00] \\
        & Cross-family: Shapes & 99.98 [99.96, 99.99] & 99.94 [99.91, 99.97] & 0.01 [0.00, 0.01] \\
        & Cross-family: Real-object & 99.11 [98.87, 99.32] & 98.41 [98.01, 98.80] & 9.30 [6.94, 12.04] \\
        \addlinespace
        4-task macro & In-family held-out & 99.97 [99.95, 99.98] & 99.96 [99.95, 99.98] & 0.35 [0.13, 0.60] \\
        & Cross-family: Shapes & 97.74 [97.51, 97.96] & 97.36 [97.10, 97.61] & 13.47 [12.43, 14.50] \\
        & Cross-family: Real-object & 99.77 [99.71, 99.82] & 99.58 [99.48, 99.68] & 2.33 [1.69, 2.98] \\
        \bottomrule
    \end{tabular}%
    }
\end{table}

\paragraph{Results.}
As shown in Table~\ref{tab:stage1_support_generalization}, Stage I nearly perfectly separates held-out in-family assets, with macro-average AUROC/AUPRC of $99.97\%/99.96\%$ and FPR@95TPR of $0.35\%$. Separation also transfers to the two cross-family appearance sets: the macro-average AUROC/AUPRC is $97.74\%/97.36\%$ for Shapes and $99.77\%/99.58\%$ for Real-object distractors. These results indicate that Stage I does not rely only on memorizing the asset instances used for gradient-based optimization.

The transfer is nevertheless task dependent. Push-T with Shapes is the principal failure mode, with AUROC/AUPRC of $90.99\%/89.48\%$ and FPR@95TPR of $53.86\%$. At the deployed threshold $\bar R=0.5$, Stage I rejects $87.17\%$ of nuisance cells while incorrectly rejecting $0.95\%$ of valid clean cells; reaching $95\%$ nuisance recall therefore requires moving the threshold into a dense region of clean responses. A plausible explanation is that simple geometric distractors share local shape and color cues with the normal Push-T elements. OGBench-Cube with Real-object distractors is the second most difficult condition, with FPR@95TPR of $9.30\%$, although its AUROC and AUPRC remain above $98\%$.

\begin{figure}[htbp]
    \centering
    \includegraphics[width=\textwidth]{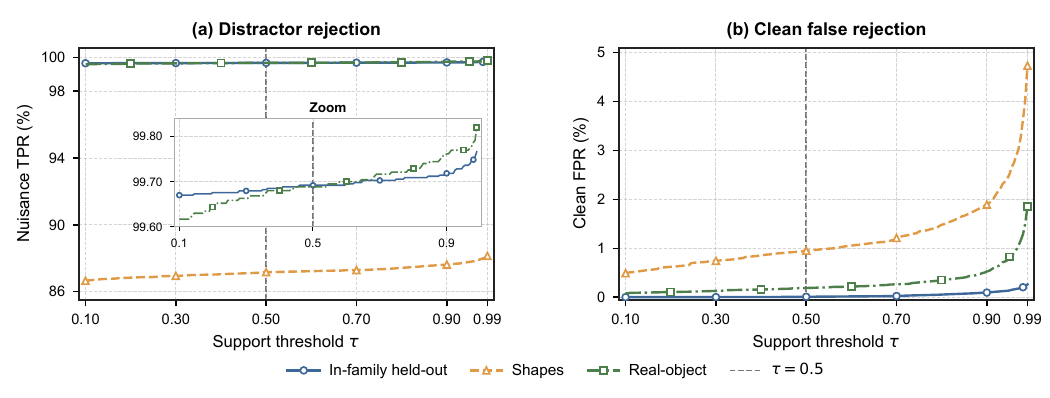}
    \caption{Sensitivity of Stage-I Support Filtering to $\tau$ on Push-T. (a) Distractor rejection rate; the inset magnifies the two near-overlapping curves. (b) False rejection of valid clean cells, excluding the ignored boundary band. Values are case-macro means over 500 images per family with five distractors. Dashed vertical lines mark the default $\tau=0.5$.}
    \label{fig:threshold_sensitivity}
\end{figure}

\paragraph{Threshold sensitivity.}
With a fixed Push-T checkpoint, we sweep $\tau\in[0.1,0.99]$ using the same cases as above (Fig.~\ref{fig:threshold_sensitivity}). For $\tau\in[0.1,0.9]$, distractor rejection remains within $99.67$--$99.72\%$ for held-out in-family assets and $99.62$--$99.76\%$ for Real-object distractors. At the default $\tau=0.5$, their valid-clean false rejection rates are $0.01\%$ and $0.19\%$, respectively. For Shapes, increasing $\tau$ from $0.5$ to $0.99$ raises distractor rejection from $87.17\%$ to $88.15\%$, while clean false rejection rises from $0.95\%$ to $4.73\%$. This sweep shows a broad plateau in distractor rejection at intermediate thresholds, while stricter gating increasingly rejects valid clean locations.

\paragraph{Scope and limitations.}
The held-out in-family assets are excluded from gradient-based optimization but are used for validation forward passes, so this condition measures transfer beyond the optimization assets rather than exposure-free evaluation. In addition, all three families use the same resizing, positioning, and alpha-compositing mechanism. The results therefore establish transfer of supervised local separation across distractor instances and most cross-family appearances, but not calibrated density estimation or general OOD detection. Finally, each task is evaluated with one trained checkpoint; the confidence intervals quantify case-level uncertainty and do not include variation across independently trained models.

\section{Planning Failures under 3D Visual Clutter}
\label{app:3d_planning_failures}

We examine a paired clean/cluttered planning case from the OGBench-Cube evaluation in Section~\ref{sec:3d_distractors}. DSSF uses the same checkpoint trained with PrismLayersPro 2D distractor augmentation; the 3D distractors are unseen during training, and no fine-tuning or test-time adaptation is used.

\begin{figure}[htbp]
    \centering
    \includegraphics[width=\textwidth]{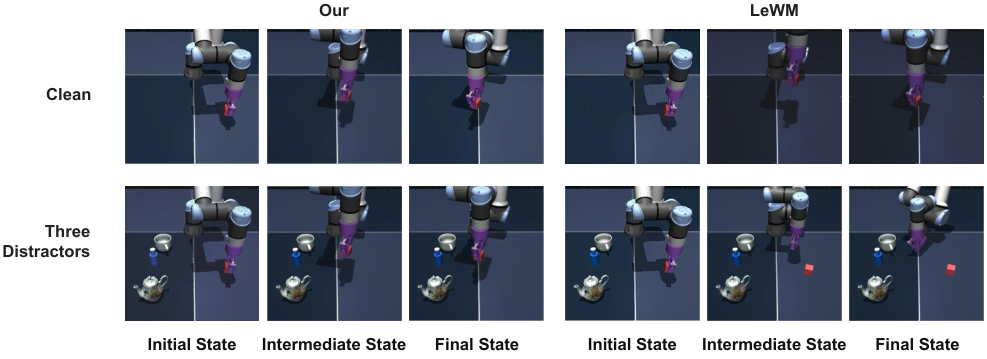}
    \caption{A paired planning case on OGBench-Cube. Left: DSSF; right: LeWM. Top: clean scene; bottom: the same task with three scene-rendered 3D distractors. Each sequence shows initial, intermediate, and final states. Both methods succeed in the clean scene, while only DSSF succeeds in the cluttered scene.}
    \label{fig:3d_planning_failures}
\end{figure}

As shown in Fig.~\ref{fig:3d_planning_failures}, both DSSF and LeWM reach the goal in the clean scene. After three task-irrelevant objects---a bottle, a cup, and a teapot---are added, DSSF still reaches the goal, whereas LeWM leaves the cube on the table and fails to complete the task. This paired example connects scene-rendered visual clutter to a concrete planning failure and complements the aggregate results in Table~\ref{tab:3d_distractors}.

\section{Encoder Architecture Ablation}
\label{app:encoder_ablation}

To select a backbone that balances robustness to visual distractors and computational cost, Table~\ref{tab:encoder_ablation} compares four encoders under $0$, $1$, $3$, and $5$ distractors and reports their parameter counts and per-image forward-pass FLOPs. All rows use the LeWM predictor and training objective and differ only in their visual encoder; the ResNet-18 configuration is denoted CNN-LeWM in the module-level ablation. Each encoder uses the same protocol with three evaluation seeds and 500 evaluation trajectories per seed, as described in the main paper.
ResNet-18 achieves a clean success rate of $88.93\%$, close to the best-performing DenseNet-121 ($90.47\%$), while obtaining the highest mean success rate in all three distractor settings. With five distractors, it outperforms the second-best ConvNeXt-Tiny by $9.06$ percentage points while using $59.8\%$ fewer parameters and $59.3\%$ fewer FLOPs. ResNet-18 also requires fewer FLOPs than DenseNet-121. Although EfficientNet-B0 is the most lightweight encoder, its success rates under distractors are substantially lower. We therefore select ResNet-18 as the visual backbone based on its balance between distractor robustness and computational cost.
\begin{table}[tb]
    \centering
    \small
    \caption{Backbone comparison under increasing visual distractors. Success rates are reported as mean $\pm$ standard deviation (\%). Params and FLOPs cover the encoder only, with FLOPs measured per image. The highest mean success rates and lowest costs are bold.}
    \label{tab:encoder_ablation}
    \resizebox{\textwidth}{!}{%
        \begin{tabular}{lcccccc}
            \toprule
            Encoder & SR@0 $\uparrow$ & SR@1 $\uparrow$ & SR@3 $\uparrow$ & SR@5 $\uparrow$ & Params (M) $\downarrow$ & FLOPs (G) $\downarrow$ \\
            \midrule
            ConvNeXt-Tiny
            & $88.40 \pm 2.31$ & $63.07 \pm 2.39$ & $28.67 \pm 1.47$ & $14.27 \pm 0.90$ & 27.820 & 8.910 \\
            DenseNet-121
            & $\mathbf{90.47} \pm 1.29$ & $57.87 \pm 1.70$ & $22.60 \pm 2.20$ & $11.67 \pm 0.64$ & 6.954 & 5.666 \\
            EfficientNet-B0
            & $84.47 \pm 1.75$ & $40.13 \pm 1.14$ & $10.87 \pm 0.58$ & $6.47 \pm 1.67$ & \textbf{4.008} & \textbf{0.769} \\
            ResNet-18
            & $88.93 \pm 0.61$ & $\mathbf{63.87} \pm 2.84$ & $\mathbf{35.27} \pm 2.55$ & $\mathbf{23.33} \pm 3.45$ & 11.177 & 3.627 \\
            \bottomrule
        \end{tabular}
    }
\end{table}

\section{Comparison with a Supervised MLP Mask Gate}
\label{app:mask_gate_comparison}

To isolate the contribution of the prototype bank, we compare a conventional two-layer MLP mask predictor with the prototype-based Support Only variant on Push-T. Both variants omit Control-Factor Selection and densely aggregate the features passing their respective gates. They use identical distractor augmentation, synthetic masks, visual backbone, latent predictor, auxiliary action-recovery loss, and per-episode CEM planning budget; only the Stage-I support estimator differs. We use the same distractor and Gaussian-noise settings as Table~\ref{tab:dssf_internal_ablation}. Across three evaluation seeds, structured distractors use 500 episodes per seed for both gates; Gaussian noise uses 500 for MLP and 50 for Prototype.

\begin{table}[htbp]
    \centering
    \small
    \caption{Comparison of supervised Stage-I gates on Push-T without Control-Factor Selection. Prototype denotes Support Only from Table~\ref{tab:dssf_internal_ablation}. Planning success rates (\%) are mean $\pm$ standard deviation across three evaluation seeds. Gaussian noise uses $\sigma=0.03$, $0.08$, and $0.15$ for Low, Medium, and High, respectively, with pixels normalized to $[0,1]$. The higher mean in each column is bold.}
    \label{tab:mask_gate_comparison}
    \setlength{\tabcolsep}{3pt}
    \resizebox{\textwidth}{!}{%
    \begin{tabular}{@{}lccccccc@{}}
        \toprule
        \multirow{2}{*}{Gate}
        & \multicolumn{4}{c}{Number of Distractors}
        & \multicolumn{3}{c}{Gaussian Noise} \\
        \cmidrule(lr){2-5}
        \cmidrule(lr){6-8}
        & SR@0 $\uparrow$ & SR@1 $\uparrow$ & SR@3 $\uparrow$ & SR@5 $\uparrow$
        & Low & Medium & High \\
        \midrule
        MLP
        & $80.93 \pm 0.12$ & $\mathbf{83.80} \pm 1.80$
        & $69.80 \pm 1.04$ & $64.93 \pm 0.95$
        & $34.00 \pm 5.33$ & $16.80 \pm 1.56$ & $\mathbf{10.53} \pm 5.35$ \\
        Prototype
        & $\mathbf{86.20} \pm 0.35$ & $81.27 \pm 1.63$
        & $\mathbf{75.47} \pm 0.61$ & $\mathbf{70.13} \pm 0.61$
        & $\mathbf{36.00} \pm 5.29$ & $\mathbf{18.00} \pm 2.00$ & $10.00 \pm 5.29$ \\
        \bottomrule
    \end{tabular}%
    }
\end{table}

As shown in Table~\ref{tab:mask_gate_comparison}, prototype-based filtering improves clean success from $80.93\%$ to $86.20\%$ and increases SR@3 and SR@5 by $5.67$ and $5.20$ percentage points, respectively. The MLP gate has a higher mean success rate with one distractor ($83.80\%$ versus $81.27\%$). Under Gaussian noise, both gate-only variants degrade substantially, with small differences relative to the reported variability. The comparison therefore supports an empirical benefit of the prototype bank under more substantial structured interference, rather than a uniform advantage across all perturbations.

The second stage provides a complementary benefit: Table~\ref{tab:dssf_internal_ablation} shows that adding Control-Factor Selection to the prototype gate raises medium-noise success from $18.00\%$ to $64.67\%$. Thus, the gate comparison isolates Stage-I filtering under matched supervision, while the existing internal ablation assesses the additional robustness provided by sparse control-relevant selection under dense perturbations.

\section{Computational Efficiency}
\label{app:computational_efficiency}

We further compare the computational efficiency of the different methods. All experiments are conducted on a single NVIDIA L40S GPU with 48\,GB of memory, on a server equipped with an Intel(R) Xeon(R) Platinum 8480+ processor and 24 CPU cores. For a fair comparison, all methods use a consistent input specification and CEM planning configuration.
Table~\ref{tab:computational_efficiency} reports the number of model parameters, the FLOPs of a single forward step, and the latency of a complete CEM planning procedure. The FLOPs include visual encoding and one latent-prediction step, whereas Planning Time measures the end-to-end latency of the full CEM optimization.
DSSF uses fewer parameters and fewer single-step FLOPs than its LeWM baseline while retaining low planning latency. Although Support Filtering and Control Selection introduce additional encoding overhead, the complete CEM planning procedure of DSSF remains below one second and is substantially faster than the DINOv2-based DINO-WM variants.

\begin{table}[htbp]
    \centering
    \caption{
        Computational efficiency comparison.
        All results are measured on a single NVIDIA L40S GPU (48\,GB),
        with 24 CPU cores and an Intel(R) Xeon(R) Platinum 8480+ processor.
        Planning Time is the end-to-end latency, in milliseconds, of one complete CEM planning procedure.
    }
    \label{tab:computational_efficiency}
    \resizebox{0.7\textwidth}{!}{%
        \begin{tabular}{lccc}
            \toprule
            Method
            & Params (M) $\downarrow$
            & FLOPs (G) $\downarrow$
            & Planning Time (ms) $\downarrow$ \\
            \midrule

            PLDM
            & 18.03 & 10.26 & $482.60 \pm 0.77$ \\
            DINO-WM
            & 41.75 & 80.98 & $76806.79 \pm 164.19$ \\
            DINO-WM+Prop
            & 42.25 & 81.74 & $75146.53 \pm 181.48$ \\
            LeWM
            & 18.03 & 10.26 & \textbf{$326.24 \pm 0.28$} \\

            DSSF (Ours)
            & \textbf{13.44}
            & \textbf{6.41}
            & $442.08 \pm 0.36$ \\

            \bottomrule
        \end{tabular}
    }
\end{table}

\section{Selection of Support Prototypes and Control Top-K}
\label{app:selection_hyperparameters}

\begin{figure}[htbp]
    \centering
    \includegraphics[width=0.8\textwidth]{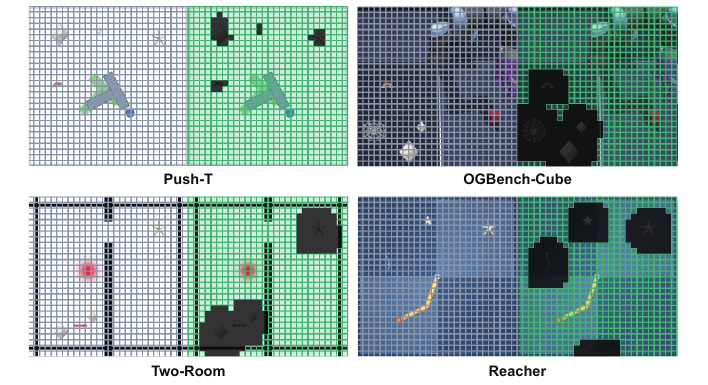}
    \caption{Representative examples of prototype-based support filtering on four tasks. Each pair shows the input on the left and retained grid positions in green on the right. Non-distractor regions, including normal backgrounds, are largely retained, while distractor regions are suppressed.}
    \label{fig:support_prototype_selection}
\end{figure}

\paragraph{Number of support prototypes.}
We determine the number of Support prototypes $K_s$ based on qualitative observations during experimentation. For $K_s\in\{20,30,40,50\}$, the model consistently distinguishes non-distractor regions from distractor regions across all four tasks: content compatible with the clean training data, including normal backgrounds, receives high Support responses, whereas responses in distractor regions are suppressed. Figure~\ref{fig:support_prototype_selection} shows representative examples of this filtering behavior. We therefore choose the smallest empirically effective setting, $K_s=20$, to reduce prototype storage and matching costs while preserving this discriminative behavior. This is a visualization-based empirical choice rather than an exhaustive search for the optimal number of prototypes.

\begin{figure}[tbp]
    \centering
    \includegraphics[width=0.8\textwidth]{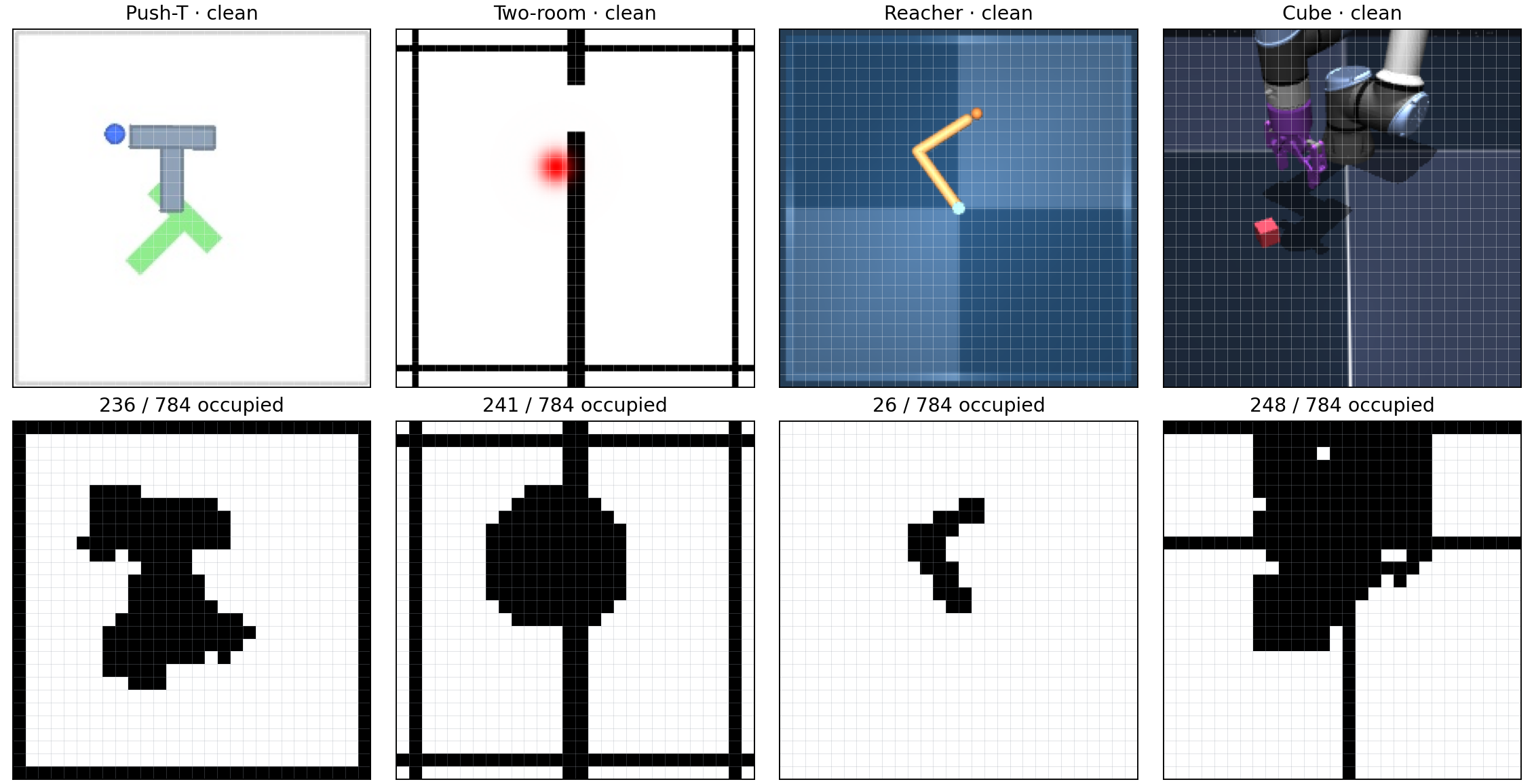}
    \caption{Foreground occupancy on the $28\times28$ factor grid. Top: clean observations; bottom: occupied cells in black. Each example is closest to its task's median occupancy among 1500 clean initial observations. The occupied-cell counts are 236, 241, 26, and 248 out of 784. These are input-image statistics, not predicted Support Gates or selected Control factors.}
    \label{fig:foreground_grid_occupancy}
\end{figure}

\paragraph{Control Top-K budget.}
We use foreground-grid occupancy in clean images as a reference for the spatial budget $K_c$ of Control factors. A $224\times224$ image is partitioned into a $28\times28$ grid of 784 cells, each corresponding to an $8\times8$ pixel region. Non-background pixels are the complement of the task-specific RGB background masks defined in Appendix~\ref{app:distractor_injection}, before the three-pixel dilation used for distractor placement. A cell is occupied if any of its $8\times8$ pixels is non-background. Figure~\ref{fig:foreground_grid_occupancy} shows representative examples from the four tasks. For each task, we measure 500 clean initial evaluation observations under each of three evaluation seeds, yielding 1,500 observations in total. The mean occupancy ratios for Push-T, Two-Room, Reacher, and OGBench-Cube are $29.91\%$, $30.67\%$, $3.25\%$, and $31.62\%$, respectively.

Because the three tasks with higher occupancy exhibit a typical spatial scale of approximately $30\%$, we adopt a shared $30\%$ selection budget:
\begin{equation}
    K_c=\left\lfloor0.30\times784\right\rfloor=235.
    \label{eq:control_topk_budget}
\end{equation}
This ratio provides an empirical basis for sparse selection; it is neither an upper bound on per-frame occupancy nor a guarantee that all foreground content is retained. The occupancy statistics include scene structures such as walls and goal markers and are used only to set the selection budget. The actual Control factors are selected from candidate locations passing the Support Gate according to their Control scores, rather than being specified by foreground masks.

\section{Effect of Auxiliary Action Decoding}
\label{app:action_decoding}

\begin{figure}[tbhp]
    \centering
    \begin{minipage}[t]{0.26\textwidth}
        \centering
        \includegraphics[width=\linewidth]{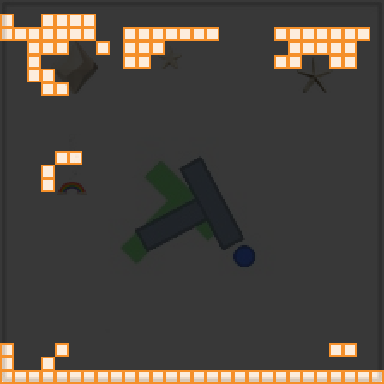}\par
        {\small (a) Without action decoding\par}
    \end{minipage}
    \begin{minipage}[t]{0.26\textwidth}
        \centering
        \includegraphics[width=\linewidth]{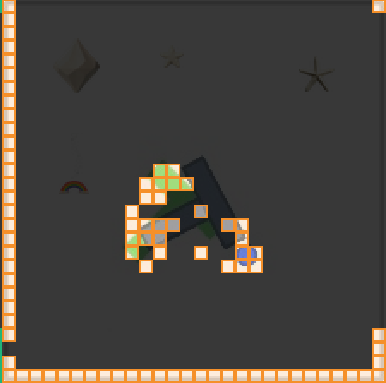}\par
        {\small (b) With action decoding\par}
    \end{minipage}
    \caption{Qualitative effect of auxiliary action decoding on Control-factor selection in Push-T. Orange cells denote selected locations. Action decoding shifts selection from the background and image boundaries toward the pusher and T-shaped block. The grids have different resolutions and are not directly comparable quantitatively.}
    \label{fig:action_decoding_selection}
\end{figure}

Figure~\ref{fig:action_decoding_selection} compares Control-factor selection on Push-T with and without auxiliary action decoding. Without this objective, the selected cells concentrate largely on the static background and image boundaries. With action decoding, the selection shifts toward the pusher and the T-shaped block, although some boundary cells remain selected. The no-decoding variant removes only the auxiliary action-decoding loss ($\lambda_{\mathrm{act}}=0$); actions remain inputs to the dynamics predictor.

This behavior highlights why Support Filtering alone is insufficient for control-relevant state construction. Normal backgrounds are also supported by the training distribution and can therefore pass the Support Gate despite being unrelated to task dynamics. By requiring actions to be recovered from adjacent latent states, the auxiliary objective encourages the representation to retain factors that reflect action-induced transitions. The visualization complements the planning improvements in Table~\ref{tab:module_ablation}, providing qualitative evidence that action decoding guides the Control-Factor Selector toward dynamics-relevant regions.

\section{Detailed Planning Results}
\label{app:detailed_planning_results}

\begin{table}[tbhp]
    \centering
    \small
    \caption{Detailed planning success rates (\%) corresponding to Fig.~\ref{fig:Planning_under_Increasing_Visual_Distractors}. Values are mean $\pm$ standard deviation across three evaluation seeds. The highest mean in each task and column is bold; --- denotes results not reported.}
    \label{tab:detailed_planning_results}
    \setlength{\tabcolsep}{4pt}
    \begin{tabular}{llcccc}
        \toprule
        Task & Method & SR@0 $\uparrow$ & SR@1 $\uparrow$ & SR@3 $\uparrow$ & SR@5 $\uparrow$ \\
        \midrule
        \multirow{6}{*}{\textbf{Push-T}} & PLDM & $72.20 \pm 0.92$ & $54.53 \pm 3.52$ & $32.87 \pm 2.90$ & $20.20 \pm 1.31$ \\
        & DINO-WM & $48.67 \pm 2.31$ & $10.00 \pm 2.00$ & $8.00 \pm 2.00$ & $6.67 \pm 1.15$ \\
        & DINO-WM+Prop & $60.00 \pm 5.29$ & $40.67 \pm 11.02$ & $34.00 \pm 5.29$ & $32.00 \pm 2.00$ \\
        & LeWM & $85.07 \pm 2.04$ & $65.33 \pm 3.26$ & $39.80 \pm 2.95$ & $28.60 \pm 0.20$ \\
        & SMWM & $85.87 \pm 2.44$ & $52.13 \pm 1.68$ & $25.60 \pm 2.23$ & $24.13 \pm 1.36$ \\
        & DSSF & $\mathbf{87.93} \pm 0.99$ & $\mathbf{84.73} \pm 1.63$ & $\mathbf{79.40} \pm 1.40$ & $\mathbf{70.13} \pm 1.21$ \\
        \midrule
        \multirow{6}{*}{\textbf{Two-Room}} & PLDM & $98.33 \pm 1.15$ & $79.40 \pm 3.49$ & $37.60 \pm 4.16$ & $26.13 \pm 4.03$ \\
        & DINO-WM & $\mathbf{100.00} \pm 0.00$ & $79.53 \pm 3.87$ & $72.93 \pm 1.30$ & $54.80 \pm 3.94$ \\
        & DINO-WM+Prop & $98.33 \pm 0.31$ & $90.33 \pm 1.15$ & $76.80 \pm 1.11$ & $48.87 \pm 1.15$ \\
        & LeWM & $81.87 \pm 3.06$ & $78.27 \pm 4.00$ & $68.67 \pm 6.93$ & $59.40 \pm 2.31$ \\
        & SMWM & $89.53 \pm 0.46$ & $89.53 \pm 3.50$ & $87.60 \pm 1.25$ & $87.80 \pm 3.67$ \\
        & DSSF & $99.60 \pm 0.20$ & $\mathbf{99.67} \pm 0.23$ & $\mathbf{99.13} \pm 0.23$ & $\mathbf{98.93} \pm 0.23$ \\
        \midrule
        \multirow{6}{*}{\textbf{Reacher}} & PLDM & $\mathbf{86.60} \pm 2.00$ & $56.93 \pm 5.28$ & $25.67 \pm 4.00$ & $20.53 \pm 1.15$ \\
        & DINO-WM & $26.27 \pm 1.27$ & $28.60 \pm 3.83$ & $23.00 \pm 2.12$ & $13.33 \pm 3.95$ \\
        & DINO-WM+Prop & --- & --- & --- & --- \\
        & LeWM & $78.33 \pm 2.00$ & $59.93 \pm 2.31$ & $35.13 \pm 7.21$ & $20.73 \pm 7.02$ \\
        & SMWM & $56.33 \pm 1.22$ & $65.73 \pm 4.24$ & $46.27 \pm 2.05$ & $48.20 \pm 3.64$ \\
        & DSSF & $84.47 \pm 1.10$ & $\mathbf{78.33} \pm 1.63$ & $\mathbf{77.93} \pm 2.73$ & $\mathbf{79.27} \pm 0.81$ \\
        \midrule
        \multirow{6}{*}{\textbf{OGBench-Cube}} & PLDM & $60.13 \pm 2.31$ & $54.60 \pm 2.00$ & $55.27 \pm 1.15$ & $48.93 \pm 6.00$ \\
        & DINO-WM & $75.20 \pm 3.42$ & $64.07 \pm 1.68$ & $63.87 \pm 3.37$ & $44.80 \pm 4.57$ \\
        & DINO-WM+Prop & --- & --- & --- & --- \\
        & LeWM & $68.00 \pm 4.16$ & $58.87 \pm 2.00$ & $56.00 \pm 3.08$ & $48.60 \pm 2.00$ \\
        & SMWM & $\mathbf{88.13} \pm 3.69$ & $76.13 \pm 2.16$ & $67.67 \pm 3.21$ & $58.47 \pm 4.70$ \\
        & DSSF & $74.87 \pm 0.31$ & $\mathbf{76.40} \pm 0.80$ & $\mathbf{75.27} \pm 1.51$ & $\mathbf{73.33} \pm 4.16$ \\
        \bottomrule
    \end{tabular}
\end{table}

Table~\ref{tab:detailed_planning_results} provides the complete numerical results corresponding to Fig.~\ref{fig:Planning_under_Increasing_Visual_Distractors} in the main paper. $SR@n$ denotes the planning success rate with $n$ distractors, with $SR@0$ corresponding to the clean setting. Results are reported as percentages (mean $\pm$ standard deviation). DINO-WM+Prop denotes the variant with additional proprioceptive inputs.

\section{Training Details}
\label{app:training_details}

\begin{center}
    \setlength{\fboxsep}{8pt}
    \fbox{%
    \begin{minipage}{\dimexpr\textwidth-2\fboxsep-2\fboxrule\relax}
    \small
    \setlength{\baselineskip}{12pt}
    \setlength{\parskip}{0pt}
    \renewcommand{\algorithmicrequire}{\textbf{Input:}}
    \renewcommand{\algorithmicensure}{\textbf{Output:}}
    \refstepcounter{pseudocode}\label{alg:dssf_training}
    \textbf{Algorithm~\thepseudocode: DSSF Encoder and Latent Dynamics Training}
    \begin{algorithmic}[1]
        \Require Offline trajectories $\mathcal D$; augmentation $A$; $K_s$, $\tau$, $K_c$; loss weights $\lambda_{\mathrm{sig}},\lambda_{\mathrm{sup}},\lambda_{\mathrm{act}}$.
        \Ensure Trained encoder $E_{\mathrm{DSSF}}$ and predictor $P_\phi$.
        \State Initialize $E_{\mathrm{DSSF}}$ (backbone, projections, Support bank $\mathcal S=\{s_k\}_{k=1}^{K_s}$, and selector $C_\psi$), $P_\phi$, and action decoder $D_\omega$.
        \For{each training mini-batch}
            \State Sample clips $(o_{0:T},a_{0:T-1})$ from $\mathcal D$ using Table~\ref{tab:training_settings}; draw one shared layout $d$ per clip (Appendix~\ref{app:distractor_injection}).
            \For{each frame $o_t$ in the sampled clips}
                \State Apply $\tilde o_t=A(o_t;d)$ with the clip's layout and record the distractor mask $M_t$.
                \State Extract $(\mathbf H_t^s,\mathbf H_t^d)$ with the shared ResNet-18 backbone.
                \State $\mathbf P_t\gets\mathcal U_2(\mathbf H_t^s)$; $\mathbf F_t\gets\Pi_{1\times1}(\mathbf H_t^d)$.
                \State \textbf{Stage I: Support Filtering}
                \State $R_{t,i}\gets\max_k\operatorname{cos}(p_{t,i},s_k)$; $\bar R_{t,i}\gets(R_{t,i}+1)/2$.
                \State Form grid-level positive $\mathcal P_t$, negative $\mathcal N_t$, and ignored regions from $M_t$ as in Section~\ref{sec:dssf}.
                \State $\ell_{\mathrm{sup},t}\gets\tfrac12\operatorname{BCE}(\bar R_{\mathcal P_t},1)+\tfrac12\operatorname{BCE}(\bar R_{\mathcal N_t},0)$.
                \State $G_{t,i}\gets\mathbf 1[\bar R_{t,i}\geq\tau]$.
                \State \textbf{Stage II: Control-Factor Selection}
                \State $f_{t,i}\gets G_{t,i}(f_{t,i}+q_i)$ \Comment{Support descriptors; in-place update}
                \State $c_{t,i}\gets C_\psi(f_{t,i})$.
                \State $H_t\gets\operatorname{TopK}_{i:G_{t,i}=1}(c_{t,i},K_c)$; normalize selected scores into $\alpha_{t,i}$.
                \State $z_t\gets\operatorname{Projector}\!\left(W_o\sum_{i\in H_t}\alpha_{t,i}f_{t,i}\right)$.
            \EndFor
            \State Average $\ell_{\mathrm{sup},t}$ across all clips and frames to obtain $\mathcal L_{\mathrm{sup}}$.
            \State Compute causal predictions $\hat z_{1:T}\gets P_\phi(z_{0:T-1},a_{0:T-1})$ for each clip.
            \State $\mathcal L_{\mathrm{pred}}\gets\operatorname{Mean}_{b,t}\|\hat z_{t+1}-z_{t+1}\|_2^2$.
            \State $\mathcal L_{\mathrm{SIGReg}}\gets\operatorname{SIGReg}(\{z_t\})$.
            \State $\mathcal L_{\mathrm{act}}\gets\operatorname{Mean}_{b,t}\|D_\omega([z_t;z_{t+1}])-a_t\|_2^2$.
            \State $\mathcal L\gets\mathcal L_{\mathrm{pred}}+\lambda_{\mathrm{sig}}\mathcal L_{\mathrm{SIGReg}}+\lambda_{\mathrm{sup}}\mathcal L_{\mathrm{sup}}+\lambda_{\mathrm{act}}\mathcal L_{\mathrm{act}}$.
            \State Backpropagate $\mathcal L$ using STEs for the hard Support Gate and Top-$K_c$ selection (Eq.~\ref{eq:selection_ste}).
            \State Update all trainable encoder, predictor, and action-decoder parameters.
        \EndFor
    \end{algorithmic}
    \medskip
    \textit{$\operatorname{Mean}_{b,t}$ denotes averaging over mini-batch clips $b$ and valid time steps $t$.}
    \end{minipage}%
    }
\end{center}

\paragraph{Training setup.}
We follow the data-sampling and dynamics-prediction settings of LeWM~\citep{maes2026leworldmodel}, replacing its visual state-construction module with DSSF. The main hyperparameters are summarized in Table~\ref{tab:training_settings}. Training clips use a frame skip of 5, and the five raw actions between adjacent observations are grouped into a single action block, denoted by $a_t$ in our formulation. The predictor receives action conditioning through AdaLN and uses causal attention for next-state prediction. The current and next states are produced by a shared encoder; gradients are not stopped through the target representation, and no EMA target encoder is used. The choices of $K_s$ and $K_c$ are discussed in Appendix~\ref{app:selection_hyperparameters}.

\begin{table}[htbp]
    \centering
    \small
    \caption{Main training settings. Data sampling and predictor settings follow LeWM; the remaining entries specify the DSSF configuration used in our experiments.}
    \label{tab:training_settings}
    \begin{tabular}{ll}
        \toprule
        Setting & Value \\
        \midrule
        \multicolumn{2}{l}{\textit{Data and predictor settings shared with LeWM}} \\
        Input resolution & $224\times224$ \\
        Batch size & 128 \\
        Frames per training clip & 4 \\
        Frame-skip / actions per block & 5 \\
        Latent dimension & 192 \\
        Predictor layers / attention heads & 6 / 16 \\
        Predictor dropout & 0.1 \\
        SIGReg random projections & 1024 \\
        \midrule
        \multicolumn{2}{l}{\textit{DSSF configuration}} \\
        Evaluation checkpoint epoch & 10 \\
        Learning rate & $5\times10^{-5}$ \\
        Visual backbone & ResNet-18 \\
        Spatial factor grid & $28\times28=784$ \\
        Support prototypes $K_s$ & 20 \\
        Control selection budget $K_c$ & 235 \\
        Support threshold $\tau$ & 0.5 \\
        \bottomrule
    \end{tabular}
\end{table}

\paragraph{Support response and supervision.}
The raw response $R_{t,i}$ defined in Eq.~\ref{eq:support_response} is the maximum cosine similarity and therefore lies in $[-1,1]$. Before thresholding and BCE supervision, we linearly map it to $[0,1]$:
\begin{equation}
    \bar R_{t,i}=\frac{R_{t,i}+1}{2}.
    \label{eq:normalized_support_response}
\end{equation}
Accordingly, the Support Gate threshold $\tau=0.5$ is applied to $\bar R_{t,i}$, and the BCE loss also operates on this normalized response rather than on the raw cosine similarity. For a label $y\in\{0,1\}$,
\begin{equation}
    \operatorname{BCE}(\bar R,y)
    =-y\log\bar R-(1-y)\log(1-\bar R).
    \label{eq:support_bce_definition}
\end{equation}
Here, $\bar R$ denotes the normalized support score. During training, grid cells directly covered by distractors serve as negative samples, while cells outside a dilation radius of $r=3$ grid cells serve as positive samples; the intermediate neighborhood is excluded from the Support loss.

\paragraph{Discrete selection and surrogate gradients.}
We use a hard Support Gate and hard Top-$K_c$ selection during both training and inference, ensuring identical forward selection rules. Because thresholding and ranking are non-differentiable, we use a Straight-Through Estimator (STE) during training. Let $m^{\mathrm{hard}}$ denote the binary selection mask and $m^{\mathrm{soft}}$ its continuous surrogate. We define
\begin{equation}
    m^{\mathrm{STE}}
    =m^{\mathrm{soft}}
    +\operatorname{sg}\!\left(m^{\mathrm{hard}}-m^{\mathrm{soft}}\right),
    \label{eq:selection_ste}
\end{equation}
where $\operatorname{sg}$ denotes stop-gradient. In the forward pass, $m^{\mathrm{STE}}=m^{\mathrm{hard}}$; in the backward pass, gradients flow through $m^{\mathrm{soft}}$. The Support Gate uses the continuous normalized response $\bar R$ as its surrogate. For Top-$K_c$ selection, the Control scores are transformed into a sigmoid soft mask whose cutoff is adjusted to match the selection budget. The aggregation weights of selected factors remain fully differentiable. Consequently, the prediction, SIGReg, and action-decoding losses jointly update the visual backbone, Support prototypes, and Control-Factor Selector. The STE is a biased gradient approximation for discrete selection; the local stop-gradient in the equation above does not prevent end-to-end updates to the target encoder.

\paragraph{Joint objective.}
The loss weights in Eq.~\ref{eq:total_loss} are set to $\lambda_{\mathrm{sig}}=0.09$, $\lambda_{\mathrm{sup}}=1$, and $\lambda_{\mathrm{act}}=0.5$. The action decoder recovers the action block from the encoded adjacent observations $[z_t;z_{t+1}]$ and receives neither the action input nor the predictor output. This auxiliary supervision is used only during training; neither distractor masks nor the action decoder are required at test time.

\end{document}

%% file: math_commands.tex
\usepackage{amsmath,amsfonts,bm}

\def\eqref#1{equation~\ref{#1}}

\def\1{\bm{1}}

\DeclareMathAlphabet{\mathsfit}{\encodingdefault}{\sfdefault}{m}{sl}
\SetMathAlphabet{\mathsfit}{bold}{\encodingdefault}{\sfdefault}{bx}{n}



%% file: refs.bib
@inproceedings{zhou2025dinowm,
  title     = {{DINO}-{WM}: World Models on Pre-trained Visual Features Enable Zero-shot Planning},
  author    = {Zhou, Gaoyue and Pan, Hengkai and LeCun, Yann and Pinto, Lerrel},
  booktitle = {Proceedings of the 42nd International Conference on Machine Learning},
  series    = {Proceedings of Machine Learning Research},
  volume    = {267},
  pages     = {79115--79135},
  year      = {2025},
  publisher = {PMLR},
  url       = {https://proceedings.mlr.press/v267/zhou25t.html}
}

@inproceedings{sobal2025pldm,
  title     = {Learning from Reward-Free Offline Data: A Case for Planning with Latent Dynamics Models},
  author    = {Sobal, Uladzislau and Zhang, Wancong and Cho, Kyunghyun and Balestriero, Randall and Rudner, Tim G. J. and LeCun, Yann},
  booktitle = {Advances in Neural Information Processing Systems},
  volume    = {38},
  year      = {2025},
  doi       = {10.52202/085713-1465},
  url       = {https://doi.org/10.52202/085713-1465}
}

@misc{maes2026leworldmodel,
  title         = {{LeWorldModel}: Stable End-to-End Joint-Embedding Predictive Architecture from Pixels},
  author        = {Maes, Lucas and Le Lidec, Quentin and Scieur, Damien and LeCun, Yann and Balestriero, Randall},
  year          = {2026},
  eprint        = {2603.19312},
  archiveprefix = {arXiv},
  primaryclass  = {cs.LG},
  url           = {https://arxiv.org/abs/2603.19312}
}

@misc{zhao2026subjepa,
  title         = {{Sub-JEPA}: Subspace Gaussian Regularization for Stable End-to-End World Models},
  author        = {Zhao, Kai and Nie, Dongliang and Lin, Yuchen and Luo, Zhehan and Gu, Yixiao and Fan, Deng-Ping and Zeng, Dan},
  year          = {2026},
  eprint        = {2605.09241},
  archiveprefix = {arXiv},
  primaryclass  = {cs.LG},
  url           = {https://arxiv.org/abs/2605.09241}
}

@misc{zhang2026deltajepa,
  title         = {{Delta-JEPA}: Learning Action-Sensitive World Models via Latent Difference Decoding},
  author        = {Zhang, Zhenghao and Wang, Yuanxiang and Guan, Zhenyu and Yang, Yujia and Shi, Bingkang and Zong, Tianyu and Yi, Hongzhu and Chao, Guoqing and Chen, Xingchen and Yang, Tiankun and Bao, Chenxi and Yu, Tao and Zhou, Jingjing and Xu, Jungang},
  year          = {2026},
  eprint        = {2606.31232},
  archiveprefix = {arXiv},
  primaryclass  = {cs.LG},
  url           = {https://arxiv.org/abs/2606.31232}
}

@article{drg,
  title     = {Dream to Generalize: Zero-Shot Model-Based Reinforcement Learning for Unseen Visual Distractions},
  author    = {Ha, Jeongsoo and Kim, Kyungsoo and Kim, Yusung},
  journal   = {Proceedings of the AAAI Conference on Artificial Intelligence},
  volume    = {37},
  number    = {6},
  pages     = {7802--7810},
  year      = {2023},
  doi       = {10.1609/aaai.v37i6.25945},
  url       = {https://doi.org/10.1609/aaai.v37i6.25945}
}

@inproceedings{hrssm,
  title     = {Learning Latent Dynamic Robust Representations for World Models},
  author    = {Sun, Ruixiang and Zang, Hongyu and Li, Xin and Islam, Riashat},
  booktitle = {Proceedings of the 41st International Conference on Machine Learning},
  series    = {Proceedings of Machine Learning Research},
  volume    = {235},
  pages     = {47234--47260},
  year      = {2024},
  publisher = {PMLR},
  url       = {https://proceedings.mlr.press/v235/sun24n.html}
}

@misc{toso2026invariantjepa,
  title         = {{JEPA-Bisim}: Learning Robust Visual Representations for Planning with Joint-Embedding Predictive World Models},
  author        = {Toso, Leonardo F. and Shadunts, Davit and Lu, Yunyang and Geng, Gloria and Sharma, Nihal and Zhan, Donglin and Nguyen, Nam H. and Anderson, James},
  year          = {2026},
  eprint        = {2602.18639},
  archiveprefix = {arXiv},
  primaryclass  = {cs.LG},
  url           = {https://arxiv.org/abs/2602.18639}
}

@inproceedings{hafner2019planet,
  title     = {Learning Latent Dynamics for Planning from Pixels},
  author    = {Hafner, Danijar and Lillicrap, Timothy and Fischer, Ian and Villegas, Ruben and Ha, David and Lee, Honglak and Davidson, James},
  booktitle = {Proceedings of the 36th International Conference on Machine Learning},
  series    = {Proceedings of Machine Learning Research},
  volume    = {97},
  pages     = {2555--2565},
  year      = {2019},
  publisher = {PMLR},
  url       = {https://proceedings.mlr.press/v97/hafner19a.html}
}

@article{schrittwieser2020muzero,
  title   = {Mastering Atari, Go, Chess and Shogi by Planning with a Learned Model},
  author  = {Schrittwieser, Julian and Antonoglou, Ioannis and Hubert, Thomas and Simonyan, Karen and Sifre, Laurent and Schmitt, Simon and Guez, Arthur and Lockhart, Edward and Hassabis, Demis and Graepel, Thore and Lillicrap, Timothy and Silver, David},
  journal = {Nature},
  volume  = {588},
  pages   = {604--609},
  year    = {2020},
  doi     = {10.1038/s41586-020-03051-4},
  url     = {https://doi.org/10.1038/s41586-020-03051-4}
}

@article{hafner2025dreamerv3,
  title   = {Mastering Diverse Control Tasks through World Models},
  author  = {Hafner, Danijar and Pasukonis, Jurgis and Ba, Jimmy and Lillicrap, Timothy},
  journal = {Nature},
  volume  = {640},
  pages   = {647--653},
  year    = {2025},
  doi     = {10.1038/s41586-025-08744-2},
  url     = {https://doi.org/10.1038/s41586-025-08744-2}
}

@article{nvidia2025cosmos,
  title   = {Cosmos World Foundation Model Platform for Physical AI},
  author  = {{NVIDIA} and others},
  journal = {arXiv preprint arXiv:2501.03575},
  year    = {2025},
  url     = {https://arxiv.org/abs/2501.03575}
}

@inproceedings{assran2023ijepa,
  title     = {Self-Supervised Learning from Images with a Joint-Embedding Predictive Architecture},
  author    = {Assran, Mahmoud and Duval, Quentin and Misra, Ishan and Bojanowski, Piotr and Vincent, Pascal and Rabbat, Michael and LeCun, Yann and Ballas, Nicolas},
  booktitle = {Proceedings of the IEEE/CVF Conference on Computer Vision and Pattern Recognition},
  pages     = {15619--15629},
  year      = {2023},
  doi       = {10.1109/CVPR52729.2023.01499},
  url       = {https://doi.org/10.1109/CVPR52729.2023.01499}
}

@inproceedings{yarats2021image,
  title     = {Image Augmentation Is All You Need: Regularizing Deep Reinforcement Learning from Pixels},
  author    = {Yarats, Denis and Kostrikov, Ilya and Fergus, Rob},
  booktitle = {International Conference on Learning Representations},
  year      = {2021},
  url       = {https://openreview.net/forum?id=GY6-6sTvGaf}
}

@article{chen2025prismlayers,
  title   = {{PrismLayers}: Open Data for High-Quality Multi-Layer Transparent Image Generative Models},
  author  = {Chen, Junwen and Jiang, Heyang and Wang, Yanbin and Wu, Keming and Li, Ji and Zhang, Chao and Yanai, Keiji and Chen, Dong and Yuan, Yuhui},
  journal = {arXiv preprint arXiv:2505.22523},
  year    = {2025},
  doi     = {10.48550/arXiv.2505.22523},
  url     = {https://arxiv.org/abs/2505.22523}
}

@article{kuznetsova2020open,
  title   = {The Open Images Dataset V4: Unified Image Classification, Object Detection, and Visual Relationship Detection at Scale},
  author  = {Kuznetsova, Alina and Rom, Hassan and Alldrin, Neil and Uijlings, Jasper and Krasin, Ivan and Pont-Tuset, Jordi and Kamali, Shahab and Popov, Stefan and Malloci, Matteo and Kolesnikov, Alexander and Duerig, Tom and Ferrari, Vittorio},
  journal = {International Journal of Computer Vision},
  volume  = {128},
  number  = {7},
  pages   = {1956--1981},
  year    = {2020},
  doi     = {10.1007/s11263-020-01316-z},
  url     = {https://doi.org/10.1007/s11263-020-01316-z}
}

@inproceedings{wang2026univla,
  title     = {Unified Vision-Language-Action Model},
  author    = {Wang, Yuqi and Li, Xinghang and Wang, Wenxuan and Zhang, Junbo and Li, Yingyan and Chen, Yuntao and Wang, Xinlong and Zhang, Zhaoxiang},
  booktitle = {International Conference on Learning Representations},
  year      = {2026},
  url       = {https://proceedings.iclr.cc/paper_files/paper/2026/hash/82f625a28d822d2748b9f5c4f9a89bb9-Abstract-Conference.html}
}

@inproceedings{im2026twinvla,
  title     = {{TwinVLA}: Data-Efficient Bimanual Manipulation with Twin Single-Arm Vision-Language-Action Models},
  author    = {Im, HoKyun and Jeong, Euijin and Kolobov, Andrey and Fu, Jianlong and Lee, Youngwoon},
  booktitle = {International Conference on Learning Representations},
  year      = {2026},
  url       = {https://proceedings.iclr.cc/paper_files/paper/2026/hash/65475a59e2a2cb707c9462e8a308e980-Abstract-Conference.html}
}

@inproceedings{jung2024housecat6d,
  title     = {{HouseCat6D} - A Large-Scale Multi-Modal Category Level {6D} Object Perception Dataset with Household Objects in Realistic Scenarios},
  author    = {Jung, HyunJun and Wu, Shun-Cheng and Ruhkamp, Patrick and Zhai, Guangyao and Schieber, Hannah and Rizzoli, Giulia and Wang, Pengyuan and Zhao, Hongcheng and Garattoni, Lorenzo and Meier, Sven and Roth, Daniel and Navab, Nassir and Busam, Benjamin},
  booktitle = {Proceedings of the IEEE/CVF Conference on Computer Vision and Pattern Recognition},
  pages     = {22498--22508},
  year      = {2024},
  doi       = {10.1109/CVPR52733.2024.02123},
  url       = {https://doi.org/10.1109/CVPR52733.2024.02123}
}

@misc{ivashkov2026sensorimotor,
  title         = {Sensorimotor World Models: Perception for Action via Inverse Dynamics},
  author        = {Ivashkov, Petr and Balestriero, Randall and Sch{\"o}lkopf, Bernhard},
  year          = {2026},
  eprint        = {2606.20104},
  archiveprefix = {arXiv},
  primaryclass  = {cs.LG},
  url           = {https://arxiv.org/abs/2606.20104}
}

@inproceedings{caron2020swav,
  title     = {Unsupervised Learning of Visual Features by Contrasting Cluster Assignments},
  author    = {Caron, Mathilde and Misra, Ishan and Mairal, Julien and Goyal, Priya and Bojanowski, Piotr and Joulin, Armand},
  booktitle = {Advances in Neural Information Processing Systems},
  volume    = {33},
  pages     = {9912--9924},
  year      = {2020},
  url       = {https://arxiv.org/abs/2006.09882}
}

@inproceedings{roth2022patchcore,
  title     = {Towards Total Recall in Industrial Anomaly Detection},
  author    = {Roth, Karsten and Pemula, Latha and Zepeda, Joaquin and Sch{\"o}lkopf, Bernhard and Brox, Thomas and Gehler, Peter},
  booktitle = {Proceedings of the IEEE/CVF Conference on Computer Vision and Pattern Recognition},
  pages     = {14318--14328},
  year      = {2022},
  url       = {https://arxiv.org/abs/2106.08265}
}

@inproceedings{hansen2021svea,
  title     = {Stabilizing Deep {Q}-Learning with {ConvNets} and Vision Transformers under Data Augmentation},
  author    = {Hansen, Nicklas and Su, Hao and Wang, Xiaolong},
  booktitle = {Advances in Neural Information Processing Systems},
  volume    = {34},
  pages     = {3680--3693},
  year      = {2021},
  url       = {https://proceedings.neurips.cc/paper_files/paper/2021/hash/1e0f65eb20acbfb27ee05ddc000b50ec-Abstract.html}
}

@inproceedings{huang2022srm,
  title     = {Spectrum Random Masking for Generalization in Image-based Reinforcement Learning},
  author    = {Huang, Yangru and Peng, Peixi and Zhao, Yifan and Chen, Guangyao and Tian, Yonghong},
  booktitle = {Advances in Neural Information Processing Systems},
  volume    = {35},
  pages     = {20393--20406},
  year      = {2022},
  doi       = {10.52202/068431-1483},
  url       = {https://proceedings.neurips.cc/paper_files/paper/2022/hash/802a4350ca4fced76b13b8b320af1543-Abstract-Conference.html}
}

@inproceedings{yuan2022pieg,
  title     = {Pre-Trained Image Encoder for Generalizable Visual Reinforcement Learning},
  author    = {Yuan, Zhecheng and Xue, Zhengrong and Yuan, Bo and Wang, Xueqian and Wu, Yi and Gao, Yang and Xu, Huazhe},
  booktitle = {Advances in Neural Information Processing Systems},
  volume    = {35},
  pages     = {13022--13037},
  year      = {2022},
  doi       = {10.52202/068431-0946},
  url       = {https://proceedings.neurips.cc/paper_files/paper/2022/hash/548a482d4496ce109cddfbeae5defa7d-Abstract-Conference.html}
}

@inproceedings{batra2025alda,
  title     = {Zero Shot Generalization of Vision-Based {RL} Without Data Augmentation},
  author    = {Batra, Sumeet and Sukhatme, Gaurav S.},
  booktitle = {Proceedings of the 42nd International Conference on Machine Learning},
  series    = {Proceedings of Machine Learning Research},
  volume    = {267},
  pages     = {3251--3273},
  year      = {2025},
  publisher = {PMLR},
  url       = {https://proceedings.mlr.press/v267/batra25a.html}
}

@inproceedings{zhang2021dbc,
  title     = {Learning Invariant Representations for Reinforcement Learning without Reconstruction},
  author    = {Zhang, Amy and McAllister, Rowan and Calandra, Roberto and Gal, Yarin and Levine, Sergey},
  booktitle = {International Conference on Learning Representations},
  year      = {2021},
  url       = {https://openreview.net/forum?id=-2FCwDKRREu}
}

@inproceedings{fu2021tia,
  title     = {Learning Task Informed Abstractions},
  author    = {Fu, Xiang and Yang, Ge and Agrawal, Pulkit and Jaakkola, Tommi},
  booktitle = {Proceedings of the 38th International Conference on Machine Learning},
  series    = {Proceedings of Machine Learning Research},
  volume    = {139},
  pages     = {3480--3491},
  year      = {2021},
  publisher = {PMLR},
  url       = {https://proceedings.mlr.press/v139/fu21b.html}
}

@inproceedings{bharadhwaj2022infopower,
  title     = {Information Prioritization through Empowerment in Visual Model-Based {RL}},
  author    = {Bharadhwaj, Homanga and Babaeizadeh, Mohammad and Erhan, Dumitru and Levine, Sergey},
  booktitle = {International Conference on Learning Representations},
  year      = {2022},
  url       = {https://openreview.net/forum?id=DfUjyyRW90}
}

@inproceedings{zhu2023repo,
  title     = {{RePo}: Resilient Model-Based Reinforcement Learning by Regularizing Posterior Predictability},
  author    = {Zhu, Chuning and Simchowitz, Max and Gadipudi, Siri and Gupta, Abhishek},
  booktitle = {Advances in Neural Information Processing Systems},
  volume    = {36},
  pages     = {32445--32467},
  year      = {2023},
  doi       = {10.52202/075280-1409},
  url       = {https://proceedings.neurips.cc/paper_files/paper/2023/hash/6692e1b0e8a31e8de84bd90ad4d8d9e0-Abstract-Conference.html}
}
